\documentclass{article}
\usepackage{iclr2027_conference,times}

\usepackage[utf8]{inputenc}
\usepackage[T1]{fontenc}
\usepackage{enumitem}
\usepackage{booktabs}
\usepackage{amsfonts}
\usepackage{nicefrac}
\usepackage{microtype}
\usepackage{xcolor}
\usepackage{amsmath}
\usepackage{pifont}
\usepackage{graphicx}
\usepackage{multirow}
\usepackage{colortbl}
\usepackage{wrapfig}
\usepackage{url}
\usepackage{hyperref}

\newcommand{\ie}{\textit{i}.\textit{e}.}
\newcommand{\eg}{\textit{e}.\textit{g}.}
\newcommand{\etc}{\textit{etc}}

\makeatletter
\newcommand{\thickhline}{%
	\noalign {\ifnum 0=`}\fi \hrule height 1pt
	\futurelet \reserved@a \@xhline
}

\title{
Image Keys and Values are Asymmetric in \\MLLM Text-to-Image Attention
}

\author{Yiyang Liu$^{1}$, Qifan Wang$^{2}$, Dongfang Liu$^{3}$, James Chenhao Liang$^{4}$, \\
\bf Tianyang Wang$^{5}$, Ying Nian Wu$^{6}$, Heng Fan$^{7}$, Cheng Han$^{1}$ \\
\normalfont $^{1}$University of Missouri--Kansas City \quad $^{2}$Meta \quad $^{3}$Purdue University \\
\normalfont $^{4}$U.S.\ Naval Research Laboratory \quad $^{5}$University of Alabama at Birmingham \\
\normalfont $^{6}$UCLA \quad $^{7}$University of North Texas
}

\iclrfinalcopy

\begin{document}

\maketitle

\begin{abstract}
  Multimodal Large Language Models (MLLMs) integrate visual information via text-to-image (T2I) attention in the decoder. While recent studies identify various T2I attention phenomena, the underlying signals driving this attention remain underexplored. We investigate this through a structural analysis of image Key and Value representations, decomposing each into a visual prior and an instance-aware residual. This uncovers two Key--Value asymmetries: image Keys are generally prior-dominated while Values are residual-dominated; across layers, the residual grows in Values but fades in deep-layer Keys. A cross-distribution analysis further shows the Key prior is input-agnostic, retaining high similarity under extreme distributional shifts. This reveals a routing--content gap: deep layers carry rich instance-aware content in Values, yet route attention through Keys dominated by an input-agnostic prior. Notably, within the same model family, the larger model exhibits a greater instance-aware component in its image Keys, providing complementary support for residual amplification. We therefore propose \texttt{Image Key Steering}, a training-free approach that amplifies the instance-aware component of deep-layer image Keys. Across four MLLMs and ten benchmarks, \texttt{Image Key Steering} consistently improves base-model performance, with the largest gains on tasks requiring precise visual grounding.
\end{abstract}

\section{Introduction}
Multimodal Large Language Models (MLLMs) have rapidly advanced multimodal understanding~\citep{alayrac2022flamingo,yin2024survey}. By coupling vision encoders~\citep{radford2021learning,dosovitskiy2020image,zhai2023sigmoid} with large language models~\citep{touvron2023llama,touvron2023llama2,grattafiori2024llama,brown2020language,chowdhery2023palm}, architectures like LLaVA~\citep{liu2024visual}, VILA~\citep{lin2024vila}, and Qwen-VL~\citep{wang2024qwen2} achieve remarkable performance across diverse tasks, from visual question answering~\citep{antol2015vqa,hudson2019gqa,singh2019towards,mathew2021docvqa} to cross-modal reasoning~\citep{yue2024mmmu,lu2022learn}. At their core lies the decoder's attention mechanism~\citep{vaswani2017attention}, where text tokens attend to image tokens to ground generation in visual evidence. Understanding the signals governing this text-to-image (T2I) attention is therefore central to understanding MLLM behavior.

Recent works document macroscopic T2I attention phenomena, such as attention sinks~\citep{kangsee25,zhang2025shallow,choi2026sinks,fan2026visual}, head-level specialization~\citep{bi2025unveiling,kim2025interpreting,basile2025headpursuit}, and layer-wise cross-modal information flow~\citep{jiang2025devils,wu2026vision,zhang2025layer}. However, a fundamental question remains underexplored: \textit{what underlying signals in image token representations drive MLLM T2I attention?} Answering this reveals the representation-level mechanisms governing T2I attention and enables targeted intervention. We investigate this through a structural analysis of image Key and Value representations: Keys interact with text Queries to determine the attention weights, whereas Values supply the representations combined by those weights. Specifically, in \S\ref{subsec:decomposition}, we apply an ANOVA-style decomposition~\citep{song2023uncovering,doshi2026bi} at each decoder layer, separating each representation into a shared \textbf{\textit{visual prior}} and a per-image \textbf{\textit{instance-aware residual}}. This uncovers two Key--Value asymmetries:
\begin{itemize}[noitemsep, left=2pt]
    \item Image Keys are generally prior-dominated while image Values are dominated by the instance-aware residual. Thus, T2I attention routing relies heavily on shared signals, while the Values being aggregated remain strongly instance-aware (see Fig.~\ref{fig:finding1}). A cross-distribution analysis further confirms the Key prior is \textbf{\textit{input-agnostic}}, retaining high similarity even under extreme distributional shifts (see Fig.~\ref{fig:cross_input}).
    \item \textbf{Across layers}, the routing--content split widens with depth: the residual energy in image Values grows substantially in deeper layers, while that of image Keys fades (see Fig.~\ref{fig:finding2}). Deep layers thus carry rich instance-aware content in Values yet route attention through Keys dominated by an input-agnostic prior. This divergence originates within the language decoder rather than the vision components (see Appendix~\S\ref{appendix:origin-asymmetry}) and offers a plausible explanation for why deep-layer image tokens can be pruned with negligible performance loss~\citep{lin2025boosting} (see Appendix~\S\ref{appendix:pruning-discussion}).
\end{itemize}

Notably, within the same model family, the larger model exhibits a greater instance-aware component in its image Keys on average (see \S\ref{subsec:two-asymmetries}), providing complementary support for residual amplification. Together, these observations suggest that strengthening the fading Key residual may narrow the routing--content gap and better utilize the rich visual content already encoded in Values. We therefore propose \texttt{Image Key Steering} (see \S\ref{sec:method}), a training-free inference-time method that amplifies this residual in deep layers while preserving the shared visual prior. It requires only a lightweight calibration pass to estimate the visual prior, adding no parameters or fine-tuning. Across multiple MLLM architectures and a broad suite of vision-language benchmarks, \texttt{Image Key Steering} delivers consistent gains, particularly on tasks demanding precise visual grounding. Overall, amplifying the instance-aware component of image Keys offers a promising new direction for improving vision-language understanding. Our contributions are as follows:
\begin{itemize}[noitemsep, left=2pt]
    \item \textbf{We identify a routing--content gap in T2I attention through two Key--Value asymmetries.} Image Keys are generally prior-dominated while Values are residual-dominated, with the Key prior being input-agnostic and the Value residual being instance-aware. Across layers, the instance-aware Key component fades just as Values grow richest. Thus, MLLMs carry fine-grained visual content in deep layers yet route attention through signals dominated by an input-agnostic prior. A within-family comparison further shows that the larger model exhibits a greater instance-aware Key component on average, providing complementary support for residual amplification.
    \item \textbf{We propose \texttt{Image Key Steering}, a training-free inference-time method that directly closes this gap.} It amplifies the instance-aware component of image Keys in deep layers via a lightweight calibration pass, requiring no additional parameters, no fine-tuning, and integrating seamlessly into existing MLLM pipelines. The visual prior required for calibration can be estimated from a small set of unlabeled images, with performance robust to the calibration distribution.
    \item \textbf{We validate} \texttt{Image Key Steering}\textbf{ across four MLLMs and ten benchmarks spanning three task categories.} It consistently improves the base models and is competitive with or outperforms inference-time baselines across most benchmarks, with the largest gains on tasks demanding precise visual grounding (\eg, a 35\% reduction in object hallucination, CHAIR$_I$: $15.2 \to 9.8$, on LLaVA-1.5-7B). The gains hold across both 7B and 13B scales and across fixed-length (\eg, LLaVA) and dynamic-resolution visual tokenization (\eg, Qwen2-VL).
\end{itemize}

\section{Related Work} 
\subsection{Text-to-Image Attention in Multimodal Large Language Models}
Understanding how MLLMs allocate text-to-image (T2I) attention has become important for interpreting and improving cross-modal generation. Existing studies can be broadly organized along three granularities: \textit{Token-level}, \textit{Head-level}, and \textit{Layer-level}. \textit{Token-level} studies focus on the attention weights image tokens receive and on how these weights can be modulated at the token or region level to steer model behavior. For example, redistributing attention away from sink tokens to semantically relevant ones~\citep{kangsee25,zhang2025shallow}, or amplifying attention on task-relevant regions can improve perception and reduce hallucination~\citep{liu2024paying,zhangmllms25,liu2026vision}. \textit{Head-level} studies identify that a small subset of attention heads carries the bulk of image-to-text information transfer, with head selection governed by input semantics rather than low-level appearance~\citep{kim2025interpreting}. \textit{Layer-level} studies examine where visual information propagates through the decoder, with findings spanning concentration of cross-modal information flow in middle layers~\citep{kaduri2025s,jiang2025devils}, redundancy of visual tokens in deep layers that enables efficient token compression~\citep{chen2024image,lin2025boosting}, and stage-wise functional decomposition of the decoding process~\citep{yumultimodal25}.
Despite their substantial advances, these studies largely remain at the level of observable attention patterns, focusing on \textit{where} attention is allocated across tokens, heads, or layers. Much less understood is \textit{what} signals in image token representations shape this allocation. We address this gap by opening up the image Key and Value projections themselves and decomposing each into an input-agnostic visual prior and an instance-aware residual. This decomposition uncovers a routing--content gap between Keys and Values that is orthogonal to weight-level analyses, and we show that directly acting on it yields consistent improvements in vision-language understanding.

\subsection{Decomposition of Representations and Attention}
Classical decomposition methods, such as PCA, SVD, and non-negative matrix factorization, have long been used to probe the structure of high-dimensional representations~\citep{jolliffe2016principal,lee1999learning,saxe2019mathematical}. Recent work applies this perspective to transformers in two complementary ways: decomposing token representations into interpretable factors, and decomposing attention directly. For example, hidden states in language models have been analyzed in terms of global, positional, and contextual components~\citep{song2023uncovering}, and functional ANOVA has been adapted to neural representations to isolate additive and interaction effects of input factors~\citep{NeuralDecomposition}. Decomposition has also been applied directly to attention: singular value decomposition of the query-key interaction matrix has been used to study how self-attention evolves across layers in vision transformers~\citep{pan2024dissecting}, while bi-orthogonal factorization combines ANOVA-style decomposition of token activations with SVD of $QK^\top$ to disentangle positional and content contributions to attention~\citep{doshi2026bi}. These methods provide a natural lens for studying the signals encoded in image token representations. Building on this perspective, our work leverages the philosophy of factorization as a mathematical tool to uncover the underlying signals of T2I attention of MLLMs.

\section{Structural Analysis of Image Key and Value Representations}
\label{sec:what-drives-t2i}

Image Keys determine how text Queries route attention over image tokens, whereas image Values carry the visual content retrieved by that routing. We first formalize T2I attention and then decompose the image Key and Value representations at each decoder layer into a visual prior and an instance-aware residual (see \S\ref{subsec:decomposition}). Examining their within-layer composition and depth-wise evolution on LLaVA-1.5-7B~\citep{liu2024visual} reveals two Key--Value asymmetries (see \S\ref{subsec:two-asymmetries}): \textit{\textbf{\ding{182}}}~within each layer, image Keys are dominated by the prior while image Values are dominated by the instance-aware residual, with cross-distribution analysis further showing that the Key prior is input-agnostic; and \textit{\textbf{\ding{183}}}~across layers, the instance-aware residual grows steadily in Values but fades in deep-layer Keys. Together, these asymmetries produce a widening gap between the representations that route attention and those that carry visual content. Qwen2VL-7B~\citep{wang2024qwen2} also exhibits the same Key--Value contrast (Appendix~\S\ref{appendix:qwen_findings}).

\noindent\textbf{Preliminary: Text-to-Image Attention.}
Consider the $l$-th decoder layer of an MLLM. The input sequence comprises $N_i$ image tokens followed by $N_t$ text tokens, forming the concatenated representation
$\mathbf{X}^{(l)} = [\mathbf{X}^{(l)}_{\text{img}};\, \mathbf{X}^{(l)}_{\text{text}}] \in \mathbb{R}^{(N_i + N_t) \times d}$, where $d$ is the hidden dimension. The self-attention mechanism computes Query, Key, and Value projections as:
\begin{equation}
\mathbf{Q}^{(l)} = \mathbf{X}^{(l)} \mathbf{W}^{(l)}_Q, \quad
\mathbf{K}^{(l)} = \mathbf{X}^{(l)} \mathbf{W}^{(l)}_K, \quad
\mathbf{V}^{(l)} = \mathbf{X}^{(l)} \mathbf{W}^{(l)}_V,
\end{equation}
where $\mathbf{W}^{(l)}_Q, \mathbf{W}^{(l)}_K, \mathbf{W}^{(l)}_V \in \mathbb{R}^{d \times d}$ are the projection matrices. 

Focusing on the text-to-image (T2I) interaction, the image-conditional attention from text tokens (as queries) to image tokens (as keys) is defined as:
\begin{equation}
\mathbf{A}^{(l)}_{\text{T2I}}
=
\mathrm{softmax}\!\left(
\frac{
\mathbf{Q}^{(l)}_{\text{text}}
\left(\mathbf{K}^{(l)}_{\text{img}}\right)^\top
}{
\sqrt{d}
}
\right),
\label{eq:t2i-attn}
\end{equation}
where $\mathbf{Q}^{(l)}_{\text{text}} \in \mathbb{R}^{N_t \times d}$ and $\mathbf{K}^{(l)}_{\text{img}} \in \mathbb{R}^{N_i \times d}$ are the Query and Key projections of the text and image tokens, respectively. 

The corresponding image-conditional Value readout is:
\begin{equation}
\mathbf{O}^{(l)}_{\text{img} \rightarrow \text{text}}
=
\mathbf{A}^{(l)}_{\text{T2I}}\,
\mathbf{V}^{(l)}_{\text{img}},
\label{eq:t2i-output}
\end{equation}
with $\mathbf{V}^{(l)}_{\text{img}} \in \mathbb{R}^{N_i \times d}$. Image Keys thus govern \emph{where} text tokens attend (Eq.~\ref{eq:t2i-attn}), while image Values determine \emph{what} visual content is retrieved (Eq.~\ref{eq:t2i-output}). In the native decoder, the actual visual contribution is further scaled by each text Query's total attention mass on image tokens.

\subsection{Decomposing Image Keys and Values}
\label{subsec:decomposition}

Following ANOVA-style factorizations~\citep{song2023uncovering,doshi2026bi}, we decompose image Keys and Values into a shared visual prior and an instance-aware residual at each layer. For fixed-length models (\eg, LLaVA), position-wise priors absorb the global mean and shared positional structure (Eq.~\ref{eq:prior-fixed}). For dynamic-resolution models (\eg, Qwen2VL), varying token grids make grid-specific priors impractical. We therefore pool across positions (Eq.~\ref{eq:prior-variable}), leaving shared positional structure in the residual. Fixed-resolution analysis finds this component small and position-wise steering similarly effective (Appendix~\S\ref{appendix:qwen_findings}).

\noindent\textbf{Definition: Visual Prior and Instance-aware Residual.}
\label{def:prior-residual}

Let $\mathbf{h}^{(l)}(\mathbf{x}) \in \mathbb{R}^{N_i \times d}$ denote the image-side Key or Value representation at decoder layer $l$ for input image $\mathbf{x}$, where $l \in \{0, 1, \ldots, L-1\}$ and $L$ is the total number of decoder layers. For image Keys, both decomposition and steering operate before RoPE in LLaVA-1.5 and after mRoPE in Qwen2VL. Values are taken from the Value projection outputs.

Given a calibration set $\mathcal{D}_{\text{cal}}$, we decompose it as
\begin{equation}
\mathbf{h}^{(l)}(\mathbf{x})
=
\boldsymbol{\mu}^{(l)}
+
\mathbf{r}^{(l)}(\mathbf{x}),
\label{eq:decomp}
\end{equation}
where $\boldsymbol{\mu}^{(l)}$ is the \textit{visual prior}, capturing the component shared across images in $\mathcal{D}_{\text{cal}}$, and $\mathbf{r}^{(l)}(\mathbf{x})$ is the \textit{instance-aware residual}, capturing the image-specific deviation from this prior:
\begin{equation}
\mathbf{r}^{(l)}(\mathbf{x})
=
\mathbf{h}^{(l)}(\mathbf{x})
-
\boldsymbol{\mu}^{(l)}.
\label{eq:residual}
\end{equation}
We apply this decomposition separately to image Keys and image Values, yielding their respective priors 
$\boldsymbol{\mu}^{(l)}_{K}$ and $\boldsymbol{\mu}^{(l)}_{V}$, and residuals 
$\mathbf{r}^{(l)}_{K}(\mathbf{x})$ and $\mathbf{r}^{(l)}_{V}(\mathbf{x})$.

\noindent\textbf{Estimating the visual prior.}
We estimate $\boldsymbol{\mu}^{(l)}$ from a calibration set $\mathcal{D}_{\text{cal}}$ of images sampled from the target benchmark (\eg, MME~\citep{fumme25}, ScienceQA~\citep{lu2022learn}), covering a broad range of visual content (\eg, objects, scenes, landmarks, OCR, artworks, scientific diagrams, \etc). \textit{Case A.} For models with a fixed image token length $N_i$ (\eg, LLaVA~\citep{liu2024visual}), the visual prior is computed per token position as:
\begin{equation}
\boldsymbol{\mu}^{(l)}
=
\frac{1}{|\mathcal{D}_{\text{cal}}|}
\sum_{\mathbf{x} \in \mathcal{D}_{\text{cal}}}
\mathbf{h}^{(l)}(\mathbf{x})
\;\in\; \mathbb{R}^{N_i \times d}.
\label{eq:prior-fixed}
\end{equation}
\textit{Case B.} For models with variable image token lengths (\eg, Qwen2VL~\citep{wang2024qwen2}), we first apply global average pooling over image tokens before averaging across images:
\begin{equation}
\boldsymbol{\mu}^{(l)}
=
\frac{1}{|\mathcal{D}_{\text{cal}}|}
\sum_{\mathbf{x} \in \mathcal{D}_{\text{cal}}}
\mathrm{GAP}\!\left(
\mathbf{h}^{(l)}(\mathbf{x})
\right)
\;\in\; \mathbb{R}^{d},
\label{eq:prior-variable}
\end{equation}
where $\mathrm{GAP}(\cdot)$ averages over image tokens.

\noindent\textbf{Energy and its fraction.}
We measure the magnitude of each component as its mean squared energy. We further confirm the functional relevance of this decomposition through actual-Query analysis and a norm-matched residual control (Appendices~\S\ref{appendix:logit-analysis} and~\S\ref{appendix:norm-control}). For fixed-length representations, we omit the common per-element normalization factor in the expressions below, which cancels in the energy fractions. The variable-length Qwen2VL calculation is specified in Appendix~\S\ref{appendix:qwen_findings}. Specifically, the prior energy and the residual energy at layer $l$ are
\begin{equation}
E_{\text{prior}}^{(l)}
\;=\;
\bigl\|\boldsymbol{\mu}^{(l)}\bigr\|_{F}^{2},
\qquad
E_{\text{res}}^{(l)}
\;=\;
\mathbb{E}_{\mathbf{x} \sim \mathcal{D}_{\text{cal}}}
\bigl\|\mathbf{r}^{(l)}(\mathbf{x})\bigr\|_{F}^{2},
\end{equation}
and the corresponding \emph{prior-energy} and \emph{residual-energy fractions} are
\begin{equation}
\eta_{\text{prior}}^{(l)}
\;=\;
\frac{
E_{\text{prior}}^{(l)}
}{
\mathbb{E}_{\mathbf{x} \sim \mathcal{D}_{\text{cal}}}
\bigl\|\mathbf{h}^{(l)}(\mathbf{x})\bigr\|_{F}^{2}
},
\qquad
\eta_{\text{res}}^{(l)} \;=\; 1 - \eta_{\text{prior}}^{(l)}.
\label{eq:energy-fraction}
\end{equation}
We apply this decomposition separately to the Key and Value projections, denoting their priors as $\boldsymbol{\mu}^{(l)}_{K}$ and $\boldsymbol{\mu}^{(l)}_{V}$, their prior and residual energies as $E_{\text{prior},K}^{(l)}, E_{\text{res},K}^{(l)}$ and $E_{\text{prior},V}^{(l)}, E_{\text{res},V}^{(l)}$, and the corresponding prior-energy fractions as $\eta_{\text{prior},K}^{(l)}$ and $\eta_{\text{prior},V}^{(l)}$, respectively.

\subsection{Two Key--Value Asymmetries in T2I Attention: Composition and Evolution}
\label{subsec:two-asymmetries}

\begin{figure}[ht]
    \centering
    \includegraphics[width=1\textwidth]{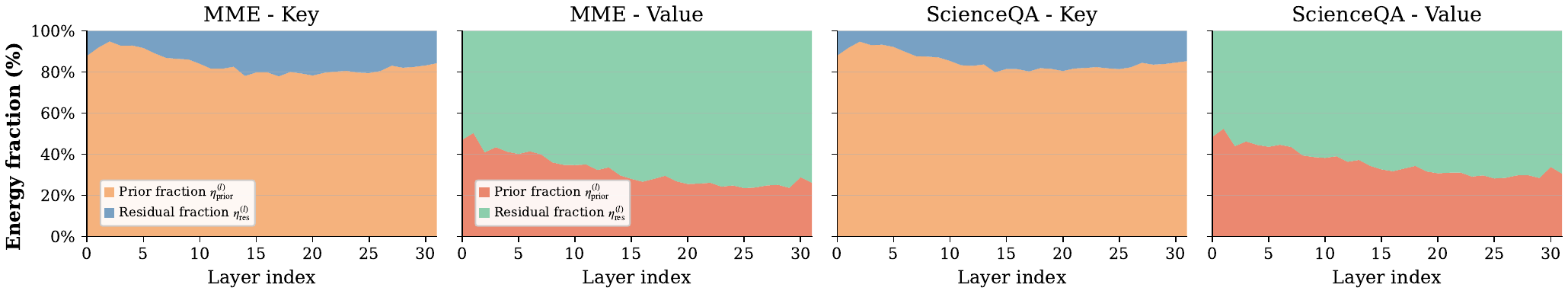}
    \caption{\textbf{Energy fractions of image Key and Value projections across decoder layers on LLaVA-1.5-7B.} Results are shown on MME (\textit{Left two}) and ScienceQA (\textit{Right two}). Image Keys are dominated by the input-agnostic prior across all layers on both benchmarks, while image Values are dominated by the instance-aware residual, growing with depth. Results on Qwen2VL-7B~\citep{wang2024qwen2} are shown in Appendix~\S\ref{appendix:qwen_findings}.}
    \vspace{-3mm}
    \label{fig:finding1}
\end{figure}

\paragraph{Asymmetry 1: Within each layer, Keys are prior-dominated while Values are residual-dominated.}
Across all decoder layers, the prior-energy fraction of image Keys, $\eta_{\text{prior},K}^{(l)}$, remains above $78\%$ on both benchmarks (see Fig.~\ref{fig:finding1}, $1^{st}$ and $3^{rd}$ panels). As shown in Fig.~\ref{fig:finding1} ($2^{nd}$ and $4^{th}$ panels), the residual-energy fraction $\eta_{\text{res},V}^{(l)}$ dominates throughout and reaches $72$--$76\%$ in deeper layers on both benchmarks. Thus, shared signals largely govern \emph{where} text tokens attend, while instance-aware Values determine \emph{what} is retrieved.

\begin{wrapfigure}{r}{0.4\textwidth}
    \centering
    \vspace{-4mm}
    \includegraphics[width=0.4\textwidth]{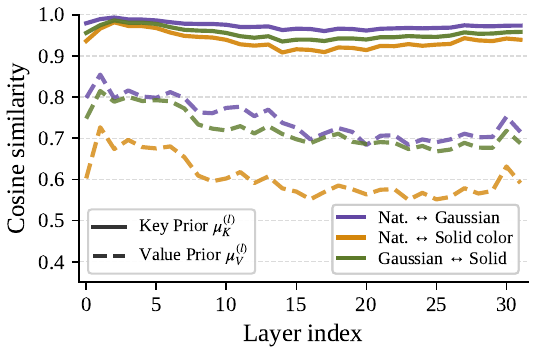}
    \vspace{-6mm}
    \caption{\textbf{Cross-distribution analysis of image Key and Value priors on LLaVA-1.5-7B.} The Key prior $\boldsymbol{\mu}^{(l)}_{K}$ remains stable across all input distributions, while the Value prior $\boldsymbol{\mu}^{(l)}_{V}$ varies substantially, revealing the Key prior as an input-agnostic property.}
    \vspace{-8mm}
    \label{fig:cross_input}
\end{wrapfigure}
The above analysis reveals that image Keys are dominated by a prior shared across the calibration set $\mathcal{D}_{\text{cal}}$. A crucial follow-up question is whether this Key prior is simply a statistical artifact of the input image distribution, or if it reflects an \textit{input-agnostic} structural bias---an intrinsic property governing how the model routes attention.
We examine this by re-estimating the prior on two input distributions that carry no natural-image statistics: Gaussian-noise images and solid random-color images. We then measure the cosine similarity between these estimates and the natural-image estimate. As shown in Fig.~\ref{fig:cross_input}, the Key prior $\boldsymbol{\mu}^{(l)}_{K}$ remains nearly invariant across all three distributions, with cosine similarity above $0.90$ at every layer. The Value prior $\boldsymbol{\mu}^{(l)}_{V}$, in contrast, varies substantially under the same intervention. Its cosine similarity drops below $0.70$ in most layers and as low as $0.55$ between natural and solid-color images, more than $0.35$ below the corresponding Key value. 

This observation suggests that the Key prior is \textbf{\textit{largely input-agnostic}}: its direction remains stable across markedly different input distributions. The Value prior, by contrast, tracks the calibration distribution and behaves as a distribution-level visual statistic. We therefore interpret the dominant Key prior as a stable routing scaffold rather than as a defect by itself. Our method preserves this prior and instead targets the layer-wise attenuation of the instance-aware Key residual established next.

\begin{figure}[ht]
    \centering
    \includegraphics[width=1\textwidth]{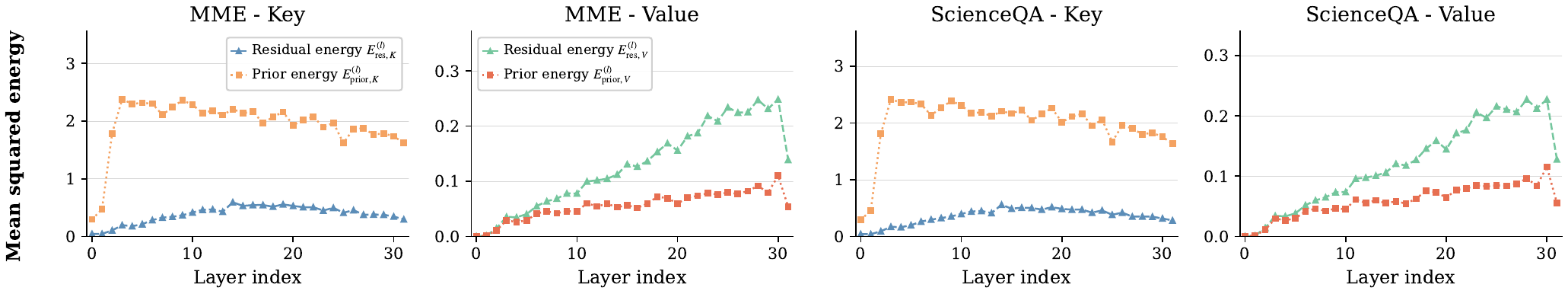}
    \caption{\textbf{Absolute energies of image Key and Value projections across decoder layers on LLaVA-1.5-7B.} Results are shown on MME (\textit{Left two}) and ScienceQA (\textit{Right two}). The prior energy dominates Key representations across all layers, while the residual energy stays small, rising to a peak around layer $14$ and declining in deeper layers. The residual energy of image Values grows steadily with depth. Both benchmarks exhibit consistent patterns despite their different image distributions.}
    \vspace{-3mm}
    \label{fig:finding2}
\end{figure}
\paragraph{Asymmetry 2: Across layers, instance-aware content accumulates in Values but fades in deep-layer Keys.}
The second asymmetry concerns how each projection evolves with depth. As shown in Fig.~\ref{fig:finding2} ($2^{nd}$ and $4^{th}$ panels), the instance-aware residual energy of image Values, $E_{\text{res},V}^{(l)}$, grows nearly monotonically from shallow to deep layers on both benchmarks, indicating that Values progressively accumulate richer instance-aware content. Image Keys follow a strikingly different trajectory. As shown in Fig.~\ref{fig:finding2} ($1^{st}$ and $3^{rd}$ panels), $E_{\text{res},K}^{(l)}$ on LLaVA-1.5-7B rises modestly through the early-to-middle layers, peaks around layer $14$, and then declines through the deeper layers. This peak coincides with a layer previously identified as important for T2I attention~\citep{zhangmllms25,kang2025your}. Beyond this peak, the instance-aware residual of Keys actively fades in precisely the layers where Values are at their richest.

\begin{wrapfigure}[14]{r}{0.38\textwidth}
    \vspace{-4mm}
    \centering
    \includegraphics[width=\linewidth]{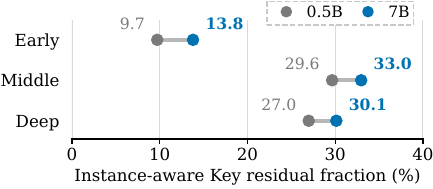}
    \vspace{-0.7cm}
    \caption{\textbf{Within-family comparison of instance-aware Key residuals.} Early, middle, and deep denote the first, middle, and final thirds of normalized decoder depth, respectively. Points show the mean residual-energy fraction within each region.}
    \label{fig:ov-key-residual}
\end{wrapfigure}
\textbf{Together,} these asymmetries reveal a routing--content gap: image Values grow increasingly instance-aware with depth, while the Keys that route attention to them remain prior-dominated and lose instance-aware signal. This gap emerges in the language decoder rather than the vision components (see Appendix~\S\ref{appendix:origin-asymmetry}). A within-family comparison offers complementary evidence: LLaVA-OneVision-7B~\citep{li2024llavaonevision} exhibits a higher mean Key residual fraction than its 0.5B variant in the early, middle, and deep thirds of the decoder (Fig.~\ref{fig:ov-key-residual}). This observation further motivates residual amplification as a way to narrow the routing--content gap. Query-level analysis further shows that the prior dominates overall routing, whereas the residual more closely captures the allocation among image tokens (see Appendix~\S\ref{appendix:logit-analysis}).

Connections to visual token pruning are discussed in Appendix~\S\ref{appendix:pruning-discussion}.

\section{Image Key Steering}
\label{sec:method}
The analysis in \S\ref{sec:what-drives-t2i} suggests a direct way to narrow the routing--content gap: strengthen the instance-aware Key residual where it fades, while preserving the prior. We therefore propose \texttt{Image Key Steering} (see Fig.~\ref{fig:method}), a training-free method that amplifies this residual in deep decoder layers.

Recall from Eq.~\ref{eq:decomp} that the image Key projection at layer $l$ admits the decomposition:
\begin{equation}
\mathbf{h}^{(l)}_{K}(\mathbf{x})
\;=\;
\boldsymbol{\mu}^{(l)}_{K}
\;+\;
\mathbf{r}^{(l)}_{K}(\mathbf{x}),
\end{equation}
where $\boldsymbol{\mu}^{(l)}_{K}$ is the input-agnostic visual prior and $\mathbf{r}^{(l)}_{K}(\mathbf{x})$ is the instance-aware residual capturing the per-image deviation from this prior. Image Key Steering modifies the image Key at each selected layer $l \in \mathcal{L}$ as:
\begin{equation}
\tilde{\mathbf{h}}^{(l)}_{K}(\mathbf{x})
\;=\;
\boldsymbol{\mu}^{(l)}_{K}
\;+\;
\alpha \cdot \mathbf{r}^{(l)}_{K}(\mathbf{x}),
\qquad
\alpha > 1, \quad l \in \mathcal{L},
\label{eq:iks}
\end{equation}
where $\alpha = 1$ recovers the unmodified model and $\alpha > 1$ injects an additional dose of instance-aware signal into the Keys that route T2I attention. In LLaVA-1.5, the modified Key projections subsequently receive the native RoPE rotation. In Qwen2VL, the prior is estimated and steering is applied directly in the post-mRoPE Key space, without a subsequent rotation. The modified Keys $\tilde{\mathbf{h}}^{(l)}_{K}(\mathbf{x})$ then enter the native decoder attention, while text-side Keys, all Values, and the remaining model parameters are kept unchanged. In practice, the prior $\boldsymbol{\mu}^{(l)}_{K}$ is estimated from a small unlabeled image set with a single forward pass; Appendix~\S\ref{appendix:ablation} provides a controlled calibration-distribution robustness check.

The form of Eq.~\ref{eq:iks} reflects three design choices, each grounded in the analysis of \S\ref{subsec:two-asymmetries} and empirically validated in ablation studies in \S\ref{sec:ablation} and Appendix~\S\ref{appendix:ablation}. \textbf{\textit{(i) Steering Keys, not Values.}} Image Values are already residual-dominated and grow richer with depth (Asymmetries~1 and~2), motivating an intervention on the fading Key residual. Value-only steering yields smaller gains than Key-only steering, and joint Key--Value steering provides no consistent additional benefit across the tested benchmarks (see Table~\ref{tab:ablation-kv}). \textbf{\textit{(ii) Amplifying the residual, not suppressing the prior.}} Closing the routing--content gap requires increasing the relative share of the instance-aware residual in the Key. Eq.~\ref{eq:iks} achieves this by scaling up the instance-aware residual while keeping the visual prior intact, since the visual prior serves as a stable, input-agnostic routing scaffold (see Fig.~\ref{fig:cross_input}); suppressing the prior, by contrast, disrupts this scaffold and degrades performance (see Table~\ref{tab:ablation-decomp}). \textbf{\textit{(iii) Targeting deep layers.}} The Key residual energy peaks in the middle and declines through deeper layers (Asymmetry~2), precisely the regime where Values are richest. Therefore, we restrict our intervention to this deeper range where the Key--Value gap is largest; mid- or shallow-layer steering substantially underperforms or corrupts the model (see Table~\ref{tab:ablation-layer}).

We keep the intervention training-free to isolate the effect of residual amplification; learnable extensions are discussed in Appendix~\S\ref{appendix:social}.

\section{Experiments}
\label{sec:experimental_setup}

\subsection{Experimental Setup}
\noindent\textbf{Implementation details.}
As mentioned in \S\ref{subsec:decomposition}, \texttt{Image Key Steering} applies to both fixed-length and dynamic-resolution MLLMs. We evaluate four base models across two scales and tokenization regimes: LLaVA-1.5-7B/13B~\citep{liu2024visual} and VILA-13B~\citep{lin2024vila} use fixed-length visual tokens, while Qwen2VL-7B~\citep{wang2024qwen2} uses resolution-dependent visual tokens. For each model, we select a steering layer set $\mathcal{L}$ once from the representation analysis and fix it across all benchmarks. We select category-level $\alpha$ values on randomly sampled 10\% subsets of MME, CV-Bench\textsuperscript{2D}, and POPE for general understanding, vision-centric reasoning, and hallucination, respectively, then freeze each value across all benchmarks in its category. We show in Appendix~\S\ref{appendix:ablation} that performance is robust across a wide range of $\alpha$. We estimate the visual prior $\boldsymbol{\mu}^{(l)}_{K}$ from a small unlabeled set with a single forward pass. See Appendix~\S\ref{appendix:implementation} for selection and calibration protocols.
Image Key Steering also yields gains across three task categories on LLaVA-OneVision-7B when the calibration set, $\alpha$, and $\mathcal{L}$ are jointly fixed (Appendix~\S\ref{appendix:ablation}, Table~\ref{tab:fixed-config-transfer}).

\noindent\textbf{Baselines.} We compare \texttt{Image Key Steering} against eight recent inference-time methods that span the main families of training-free interventions for MLLMs: contrastive-decoding approaches that contrast outputs from perturbed visual inputs or leverage auxiliary distributions (\ie, VCD~\citep{leng2024mitigating}, SID~\citep{huo2024self}, ONLY~\citep{wan2025only}, AGLA~\citep{an2025mitigating}), attention-editing approaches that directly modify attention patterns or activations (\ie, OPERA~\citep{huang2024opera}, TAME~\citep{tang2025intervening}, EVAS~\citep{zhang2025shallow}), and visual-sink mitigation (\ie, Vissink~\citep{kangsee25}). This selection covers the dominant strategies for improving MLLM generation at inference without retraining or fine-tuning.

\noindent\textbf{Benchmarks.} We evaluate on a broad suite of vision-language benchmarks organized into three categories. \textit{General vision-language understanding} (MME~\citep{fumme25}, LLaVA\textsuperscript{W}~\citep{liu2024visual}, MM-Vet~\citep{yu2023mm}, MMB\textsuperscript{en}~\citep{liu2024mmbench}, SQA\textsuperscript{I}~\citep{lu2022learn}, SEED\textsuperscript{I}~\citep{li2023seed}) measures broad multimodal competence across perception, reasoning, and knowledge-intensive QA. \textit{Vision-centric reasoning} (MMVP~\citep{tong2024eyes}, CV-Bench~\citep{tong2024cambrian}) targets fine-grained visual perception where success requires attending to subtle image details. \textit{Visual hallucination} (CHAIR~\citep{rohrbach2018object}, POPE~\citep{li2023evaluating}) measures how faithfully the model grounds its outputs in the actual image content. These three categories examine whether amplifying instance-aware signals in image Keys improves general competence, fine-grained perception, and visual grounding. Further details are provided in Appendix~\S\ref{appendix:benchmarks}.

\begin{table*}[t]
\centering
\caption{Evaluation results on \textbf{general vision-language and vision-centric tasks}. \textbf{Bold} indicates the best result within each model group, \underline{underline} indicates the second best. All baseline results are reproduced by us using the best hyperparameters reported in their original papers.}
\label{tab:general-vl}
\resizebox{\textwidth}{!}{
\begin{tabular}{l||cccccc|cc}
\toprule
\rowcolor{gray!20}
& \multicolumn{6}{c|}{\textbf{General Vision-Language}} & \multicolumn{2}{c}{\textbf{Vision-Centric}} \\
\rowcolor{gray!20}
\multirow{-2}{*}{\textbf{Method}} & \textbf{MME} & \textbf{SQA\textsuperscript{I}} & \textbf{MMB\textsuperscript{en}} & \textbf{SEED\textsuperscript{I}} & \textbf{LLaVA\textsuperscript{W}} & \textbf{MM-Vet} & \textbf{MMVP} & \textbf{CV-Bench\textsuperscript{2D}} \\
\midrule
\multicolumn{9}{c}{\textit{7B Models}} \\
\midrule
LLaVA-1.5-7B       & 1504.8 & 66.8 & 64.3 & 58.6 & 59.2 & 29.9 & 3.33  & 56.8 \\
\quad + VCD\textcolor{lightgray}{\scriptsize{[CVPR24]}}\citep{leng2024mitigating}        & 1488.5      & 63.3    & 61.4    & 58.9    & 59.2    & 29.2    & 10.0     & 53.6 \\
\quad + TAME\textcolor{lightgray}{\scriptsize{[ICLR25]}}\citep{tang2025intervening}       & \underline{1518.4}      & \underline{69.4}    & 65.3    & 59.4    & 59.5    & 30.0    & \underline{11.3}    & 61.2 \\
\quad + EVAS\textcolor{lightgray}{\scriptsize{[EMNLP25]}}\citep{zhang2025shallow}       & 1515.4      & 67.5    & \textbf{65.8}    & 60.2    & 59.6    & \underline{31.7}    & 10.7     & \underline{61.3} \\
\quad + Vissink\textcolor{lightgray}{\scriptsize{[ICLR25]}}\citep{kangsee25}    & 1513.8 & 67.3 & \underline{65.4}    & \underline{60.7}    & \underline{59.9}    & 31.0   & 9.33     & 57.6 \\
\quad \textbf{+ Ours} & \textbf{1520.6} & \textbf{69.6} & 65.1 & \textbf{61.1} & \textbf{60.9} & \textbf{32.2} & \textbf{12.0} & \textbf{61.4} \\
\midrule
Qwen2VL-7B        & 1684.6 & 74.1 & 83.0 & 77.9 & 85.3 & 56.9 & 52.0 & 63.5 \\
\quad + Vissink\textcolor{lightgray}{\scriptsize{[ICLR25]}}\citep{kangsee25}    & 1688.5      & \textbf{74.3}    & 83.3    & 78.1    & 85.7    & 57.1    & \textbf{55.3}    & 63.6 \\
\quad \textbf{+ Ours} & \textbf{1690.9} & 74.2 & \textbf{83.5} & \textbf{78.8} & \textbf{86.3} & \textbf{57.3} & 54.7 & \textbf{64.4} \\
\midrule
\multicolumn{9}{c}{\textit{13B Models}} \\
\midrule
LLaVA-1.5-13B      & 1529.9 & 71.6 & 67.7 & 61.6 & 66.7 & 34.9 & 24.7 & 58.2 \\
\quad + VCD\textcolor{lightgray}{\scriptsize{[CVPR24]}}\citep{leng2024mitigating}        & 1521.6      & 69.3    & 67.4    & 61.8    & 65.7    & 34.0    & 27.3    & 60.7 \\
\quad + EVAS\textcolor{lightgray}{\scriptsize{[EMNLP25]}}\citep{zhang2025shallow}       & \underline{1537.6}      & 72.1    & \underline{68.2}    & 62.1    & 66.9    & \underline{35.4}    & \underline{30.7}    & \underline{61.7} \\
\quad + Vissink\textcolor{lightgray}{\scriptsize{[ICLR25]}}\citep{kangsee25}    & 1534.3      & \underline{72.2}    & 68.1    & \underline{62.3}    & \underline{67.2}    & 35.1    & 28.0    & 59.6 \\
\quad \textbf{+ Ours} & \textbf{1556.6} & \textbf{73.0} & \textbf{68.3} & \textbf{62.9} & \textbf{67.6} & \textbf{35.8} & \textbf{31.3} & \textbf{62.6} \\
\midrule
VILA-13B           & 1552.6 & 73.7 & 70.3 & 62.8 & 72.7 & 36.4 & 22.7 & 58.6 \\
\quad + Vissink\textcolor{lightgray}{\scriptsize{[ICLR25]}}\citep{kangsee25}    & 1555.6      & 74.7    & \textbf{71.7}    & 63.0    & 72.4    & 37.1    & 28.0    & 59.7 \\
\quad \textbf{+ Ours} & \textbf{1578.6} & \textbf{75.1} & 71.4 & \textbf{63.8} & \textbf{74.3} & \textbf{37.3} & \textbf{31.3} & \textbf{61.3} \\
\bottomrule
\end{tabular}
}
\vspace{-0.8cm}
\end{table*}

\subsection{Main Results}
\label{sec:main-results}
Tables~\ref{tab:general-vl} and~\ref{tab:hallucination} summarize six general vision-language, two vision-centric, and two hallucination benchmarks across four MLLMs with different scales and visual tokenization schemes. We highlight three observations.

\begin{wraptable}{r}{0.6\textwidth}
\vspace{-7mm}
\centering
\caption{Hallucination evaluation on \textbf{POPE and CHAIR}. $\uparrow$/$\downarrow$ indicate higher/lower is better.
All baseline results are reproduced by us using the best hyperparameters reported in their original papers.
}
\label{tab:hallucination}
\resizebox{0.6\textwidth}{!}{
\begin{tabular}{l||cc|ccc}
\toprule
\rowcolor{gray!20}
& \multicolumn{2}{c|}{\textbf{POPE}} & \multicolumn{3}{c}{\textbf{CHAIR}} \\
\rowcolor{gray!20}
\multirow{-2}{*}{\textbf{Method}} & \textbf{F1}$\uparrow$ & \textbf{Acc}$\uparrow$ & \textbf{C}\textsubscript{S}$\downarrow$ & \textbf{C}\textsubscript{I}$\downarrow$ & \textbf{Recall}$\uparrow$ \\
\midrule
LLaVA-1.5-7B           & 85.4 & 84.0 & 51.0 & 15.2 & 75.2 \\
\quad + OPERA\textcolor{lightgray}{\scriptsize{[CVPR24]}}\citep{huang2024opera}      & 84.2 & 85.2 & 47.0 & 14.6 & 78.5 \\
\quad + VCD\textcolor{lightgray}{\scriptsize{[CVPR24]}}\citep{leng2024mitigating}        & 85.3 & 85.0 & 51.0 & 14.9 & 77.2 \\
\quad + SID\textcolor{lightgray}{\scriptsize{[ICLR25]}}\citep{huo2024self}        & 85.6 & 85.8 & \underline{44.2} & \underline{12.2} & 73.0 \\
\quad + AGLA\textcolor{lightgray}{\scriptsize{[CVPR25]}}\citep{an2025mitigating}       & 84.6 & 85.5 & \bf 43.0 & 14.1 & 78.9 \\
\quad + ONLY\textcolor{lightgray}{\scriptsize{[ICCV25]}}\citep{wan2025only}       & 85.5 & 85.1 & 49.8 & 14.3 & 75.9 \\
\quad + Vissink\textcolor{lightgray}{\scriptsize{[ICLR25]}}\citep{kangsee25}    & \textbf{86.0} & \underline{86.5} & 52.4 & 14.5 & \underline{79.1} \\
\quad \textbf{+ Ours} & \underline{85.9} & \textbf{86.9} & \underline{44.2} & \textbf{9.8} & \textbf{79.4} \\
\midrule
LLaVA-1.5-13B          & 85.9 & 85.5 & 47.2 & 13.6 & 81.4 \\
\quad + Vissink\textcolor{lightgray}{\scriptsize{[ICLR25]}}\citep{kangsee25}    & 86.2 & 86.6 & 44.0 & 11.9 & 81.7 \\
\quad \textbf{+ Ours} & \bf 86.9 & \bf 87.5 & \bf 40.8 & \bf 9.5 & \bf 82.5 \\
\midrule
Qwen2VL-7B           & 87.0 & 87.5 & 30.4 & 8.4 & \textbf{72.5} \\
\quad + Vissink\textcolor{lightgray}{\scriptsize{[ICLR25]}}\citep{kangsee25}    & 87.4 & 88.2 & 30.0 & 8.2 & 71.5 \\
\quad \textbf{+ Ours} & \textbf{88.0} & \textbf{88.7} & \textbf{28.4} & \textbf{8.1} & 71.7 \\
\bottomrule
\end{tabular}
}
\vspace{-4mm}
\end{wraptable}
\textit{\textbf{Image Key Steering consistently improves general vision-language performance.}} Across diverse MLLM architectures and scales, our method improves the corresponding base models and achieves competitive or superior results compared with inference-time interventions across most benchmarks. For example, on LLaVA-1.5-13B, it raises MME from 1529.9 to 1556.6 and SEED\textsuperscript{I} from 61.6 to 62.9, outperforming all competing approaches. Gains cover multimodal reasoning, instruction following, visual question answering, and fine-grained visual understanding. They hold for both 7B and 13B scales and for fixed-resolution (LLaVA-1.5 and VILA) and dynamic-resolution models (Qwen2-VL), suggesting that the routing--content gap identified in \S\ref{sec:what-drives-t2i} is not specific to a particular architecture or scale.
\textit{\textbf{Vision-centric tasks see particularly notable improvements.}} On benchmarks requiring precise visual grounding, Image Key Steering improves LLaVA-1.5-7B on MMVP from 3.33 to 12.0 and LLaVA-1.5-13B from 24.7 to 31.3, consistent with the prediction that fine-grained perception is most directly limited by the routing capacity of image Keys (see Appendix~\S\ref{appendix:qualitative} for qualitative examples).
\textit{\textbf{The benefits of stronger visual grounding further translate to hallucination benchmarks.}} By narrowing the routing--content gap, \texttt{Image Key Steering} strengthens grounding in visual evidence and reduces object fabrication. On LLaVA-1.5-7B, it attains the highest POPE accuracy (86.9), lowest instance-level hallucination (9.8), and highest recall (79.4) among all baselines, indicating that reduced hallucination does not sacrifice object coverage. The trend also holds at larger scale: on LLaVA-1.5-13B, CHAIR instance-level hallucination decreases to 9.5 while POPE accuracy improves to 87.5.

\subsection{Ablation Studies}
\label{sec:ablation}
\noindent\textbf{Steering Keys $vs.$ Values.}
Asymmetry~1 places the routing--content gap primarily on the Key side,
\begin{wraptable}{r}{0.45\textwidth}
\vspace{-7mm}
\centering
\caption{Ablation on Key-side, Value-side, and joint amplification. All variants use 
$\mathcal{L}=\{23,\ldots,31\}$ on LLaVA-1.5-7B.}
\label{tab:ablation-kv}
\resizebox{0.45\textwidth}{!}{
\begin{tabular}{l||ccc}
\toprule
\rowcolor{gray!20}
\textbf{Method} & \textbf{MME} & \textbf{MMVP} & \textbf{POPE Acc}$\uparrow$ \\
\midrule
Baseline          & 1504.8 & 3.33 & 84.0 \\
Keys only      & \underline{1520.6} & \textbf{12.0} & \textbf{86.9} \\
Values only    & 1505.4 & 4.6  & 84.2 \\
Keys \& Values & \textbf{1522.3} & \underline{11.3} & \underline{86.5} \\
\bottomrule
\end{tabular}
}
\vspace{-3mm}
\end{wraptable}
so our design in \S\ref{sec:method} amplifies the Key residual only. Table~\ref{tab:ablation-kv} supports this choice: amplifying Keys yields gains across all three benchmarks (\eg, MME: $1504.8 \to 1520.6$, MMVP: $3.33 \to 12.0$), while Value-only amplification produces smaller gains. Compared with Key-only steering, joint amplification slightly improves MME ($1522.3$ $vs.$ $1520.6$) but lowers MMVP ($11.3$ $vs.$ $12.0$) and POPE ($86.5$ $vs.$ $86.9$). Thus, adding Value steering provides no consistent further benefit across these benchmarks.

\begin{wraptable}{r}{0.62\textwidth}
\vspace{-7mm}
\centering
\caption{Comparison of all paths to modifying the image Key in deep layers. $\alpha$ scales the residual $\mathbf{r}^{(l)}_{K}$ and $\beta$ scales the prior $\boldsymbol{\mu}^{(l)}_{K}$. All variants use LLaVA-1.5-7B with $\mathcal{L}=\{23,\ldots,31\}$.}
\label{tab:ablation-decomp}
\resizebox{0.62\textwidth}{!}{
\begin{tabular}{l||ccc}
\toprule
\rowcolor{gray!20}
\textbf{Method} & \textbf{MME} & \textbf{MM-Vet} & \textbf{CV-Bench\textsuperscript{2D}} \\
\midrule
Baseline ($\alpha=1, \beta=1$)                              & 1504.8 & 29.9 & 56.8 \\
\midrule
Suppress prior ($\alpha=1, \beta=0.5$)                      & 1501.2 & 29.6 & 56.4 \\
Suppress prior ($\alpha=1, \beta=0$)                        & 1463.4 & 27.1 & 52.6 \\
Amplify prior ($\alpha=1, \beta=1.5$)                       & 1494.0 & 28.0 & 56.1 \\
\midrule
Joint scaling ($\alpha=1.5, \beta=1.5$)                     & \bf 1524.4 & \underline{29.9} & \underline{58.3} \\
Ours ($\alpha=1.5, \beta=1$)     & \underline{1520.6} & \textbf{32.2} & \textbf{61.4} \\
\bottomrule
\end{tabular}
}
\vspace{-7mm}
\end{wraptable}
\noindent\textbf{Amplifying the residual, not suppressing the prior.}
Eq.~\ref{eq:iks} amplifies the instance-aware residual $\mathbf{r}^{(l)}_{K}$ while keeping the prior $\boldsymbol{\mu}^{(l)}_{K}$ intact. Table~\ref{tab:ablation-decomp} compares it against all alternative ways of perturbing the image Key. Changing the prior alone degrades performance in the tested settings, whether $\boldsymbol{\mu}^{(l)}_{K}$ is suppressed or amplified, confirming that the prior acts as a stable, input-agnostic routing scaffold (Fig.~\ref{fig:cross_input}).
Joint scaling yields a small gain on MME but no improvement on MM-Vet (\ie, $29.9$ $vs.$ $29.9$), and a much smaller gain than ours on CV-Bench$^{\text{2D}}$ (\ie, $+1.5$ $vs.$ our $+4.6$), consistent with multiplicative attention sharpening that helps perception decisions but not fine-grained grounding. 
Selectively amplifying the residual delivers consistent gains across all three benchmarks, with the largest improvements on the grounding-sensitive MM-Vet and CV-Bench$^{\text{2D}}$, indicating that the instance-aware component is an effective target for closing the routing--content gap.

\begin{wraptable}{r}{0.45\textwidth}
\vspace{-7mm}
\centering
\caption{Sensitivity to $\mathcal{L}$ on LLaVA-1.5-13B with $\alpha=1.8$. \ding{55}\ denotes model corruption.}
\label{tab:ablation-layer}
\resizebox{0.45\textwidth}{!}{
\begin{tabular}{l||cc}
\toprule
\rowcolor{gray!20}
$\mathcal{L}$ & \textbf{MME} & \textbf{POPE Acc} \\
\midrule
Shallow ($\{0,\ldots,11\}$)  & \ding{55} & \ding{55} \\
Mid ($\{12,\ldots,23\}$)     & 1359.6 & 72.33 \\
Deep ($\{24,\ldots,39\}$)    & \textbf{1556.6} & \textbf{87.48} \\
\bottomrule
\end{tabular}
}
\vspace{-5mm}
\end{wraptable}
\noindent\textbf{Sensitivity to $\mathcal{L}$.}
Asymmetry~2 identifies deep layers as the regime where the Key residual fades, but Values are richest, motivating our restriction of $\mathcal{L}$ to this range. Table~\ref{tab:ablation-layer} confirms this prediction: deep-layer steering clearly outperforms mid-layer steering (\eg, MME: $1556.6$ $vs.$ $1359.6$), while shallow-layer steering corrupts the model entirely. The shallow-layer collapse further reinforces our analysis: shallow Keys are heavily prior-dominated (Asymmetry~1), so multiplicative amplification distorts the input-agnostic routing scaffold rather than enriching the residual, and this distortion compounds through the entire decoder.

\section{Conclusion}
\label{sec:conclusion}
In this work, we investigate the underlying signals within image token representations that drive text-to-image (T2I) attention in multimodal large language models (MLLMs). Through an ANOVA-style decomposition of image Keys and Values across decoder layers, we identify two consistent Key--Value asymmetries. Image Keys are generally dominated by an input-agnostic visual prior while Values are dominated by an instance-aware residual. Across layers, this asymmetry widens with depth: the instance-aware residual grows steadily in Values but fades in deep-layer Keys. Together, these asymmetries reveal a systematic gap between routing and content on the Key side of T2I attention. Building on this insight, we propose \texttt{Image Key Steering} as a training-free intervention that amplifies the instance-aware residual of image Keys in deep layers. We demonstrate that this approach consistently improves vision-language understanding across diverse benchmarks, particularly for visual grounding and hallucination reduction. Ultimately, our results suggest that the instance-aware component of image Keys is an important factor in T2I attention, offering a representation-level perspective for improving vision-language understanding in MLLMs.

\clearpage
\subsection*{Acknowledgments}
This work was funded by the National Science Foundation under Grant No.~2450068. The computing in this work was partially conducted through the NCSA Delta CPU and GPU through allocation CIS250460 from the Advanced Cyberinfrastructure Coordination Ecosystem: Services \& Support (ACCESS) program, which is supported by U.S.\ National Science Foundation grants No.~2138259, No.~2138286, No.~2138307, No.~2137603, and No.~2138296.

\subsection*{AI Use Statement}
In preparing this manuscript, generative AI tools were used for language editing. All AI-assisted edits were reviewed and verified by the authors, who take responsibility for the final content, claims, and artifacts.

\subsection*{Ethics Statement}
This work introduces no new training data or model weights and primarily inherits
the ethical profile of the underlying MLLMs. Improved visual grounding can benefit
reliability-critical applications, but it may also amplify dual-use risks such as
surveillance or automated visual data mining. We discuss these risks and responsible
deployment considerations in Appendix~\S\ref{appendix:ethics} and
Appendix~\S\ref{appendix:social}.

\subsection*{Reproducibility Statement}
The method is fully specified in \S\ref{sec:method}. Model-specific hyperparameters,
calibration details, benchmark protocols, compute resources, and additional
ablations are documented in Appendices~\S\ref{appendix:benchmarks}--\ref{appendix:reproducibility}.

{
\bibliographystyle{iclr2027_conference}
\bibliography{iclr2027_conference}
}

\clearpage
\appendix
\renewcommand{\thesection}{S\arabic{section}}
\renewcommand{\thetable}{S\arabic{table}}
\renewcommand{\thefigure}{S\arabic{figure}}
\renewcommand{\theHsection}{S\arabic{section}}
\renewcommand{\theHtable}{S\arabic{table}}
\renewcommand{\theHfigure}{S\arabic{figure}}
\setcounter{table}{0}
\setcounter{figure}{0}
\centerline{\textbf{SUMMARY OF THE APPENDIX}} 

This appendix contains additional experimental results and discussions of our paper: \textit{Image Keys and Values are Asymmetric in MLLM Text-to-Image Attention}, organized as follows:
\begin{itemize}[leftmargin=*]
\setlength\itemsep{-0.4mm}
\item \S\ref{appendix:benchmarks} provides detailed \textbf{descriptions of all evaluation benchmarks} used in our experiments.
\item \S\ref{appendix:implementation} explains the \textbf{implementation details} of Image Key Steering.
\item \S\ref{appendix:logit-analysis} provides an \textbf{actual-Query logit and attention-distribution analysis}.
\item \S\ref{appendix:qwen_findings} presents the T2I decomposition analysis under \textbf{dynamic resolution}.
\item \S\ref{appendix:origin-asymmetry} investigates the \textbf{origin of the Key--Value asymmetry} in the visual frontend versus the decoder.
\item \S\ref{appendix:pruning-discussion} discusses how the \textbf{routing--content gap relates to visual token pruning}.
\item \S\ref{appendix:ablation} provides \textbf{ablation experiments} on the amplification factor, calibration distribution, and a norm-matched cross-image residual control.
\item \S\ref{appendix:qualitative} provides the \textbf{qualitative analysis} of our method.
\item \S\ref{appendix:ethics} includes additional discussions on \textbf{ethics concerns}.
\item \S\ref{Appendix:License} shows related \textbf{asset licenses and usage terms} of our work.
\item \S\ref{appendix:reproducibility} discusses the \textbf{reproducibility} of our approach.
\item \S\ref{appendix:social} discusses the \textbf{social impact, limitations}, and directions for \textbf{future work}.
\end{itemize}

\section{Benchmark Details}
\label{appendix:benchmarks}

\paragraph{General vision-language understanding.}
We use six benchmarks to comprehensively assess multimodal competence across perception, reasoning, and knowledge-intensive question answering.
\begin{itemize}
    \item \textbf{MME}~\citep{fumme25} probes fourteen distinct capabilities ranging from object and scene recognition to OCR and commonsense reasoning; we report scores on its perception subset.
    \item \textbf{LLaVA-Bench (In-the-Wild)}~\citep{liu2024visual} presents sixty questions over twenty-four images drawn from varied contexts such as paintings, memes, and outdoor scenes, with responses scored by GPT-4 to capture open-ended generalization ability.
    \item \textbf{MM-Vet}~\citep{yu2023mm} similarly uses GPT-4 to judge the accuracy and helpfulness of model answers across 218 questions over 200 images.
    \item \textbf{MMBench-English}~\citep{liu2024mmbench} contains approximately 3,000 multiple-choice questions spanning twenty ability dimensions; each question is tested under circular permutations of the answer choices, with GPT-4 used to align free-form predictions to the option labels.
    \item \textbf{ScienceQA}~\citep{lu2022learn} is a large-scale multiple-choice dataset covering elementary and high school science across three subjects and 379 skills; we evaluate on the subset of questions that include image context.
    \item \textbf{SEED-Bench}~\citep{li2023seed} assesses spatial and semantic image understanding through multiple-choice questions; we use its image-only partition.
\end{itemize}

\paragraph{Vision-centric reasoning.}
Two benchmarks specifically target fine-grained visual perception, where correctly answering questions demands sensitivity to subtle image-level details rather than reliance on language priors.
\begin{itemize}
    \item \textbf{MMVP}~\citep{tong2024eyes} is built around CLIP-blind image pairs---visually distinct images that the CLIP encoder maps to nearly identical representations---and comprises 300 question-answer pairs designed to expose failures in low-level visual grounding.
    \item \textbf{CV-Bench}~\citep{tong2024cambrian} repurposes ground-truth annotations from ADE20k, COCO, and OMNI3D into 2,638 multiple-choice questions that test both 2D understanding (spatial relationships and object counting) and 3D understanding (depth ordering and relative distance estimation).
\end{itemize}

\paragraph{Visual hallucination.}
Two complementary benchmarks quantify how faithfully model outputs are grounded in the visual input.
\begin{itemize}
    \item \textbf{CHAIR}~\citep{rohrbach2018object} evaluates object hallucination in free-form captions by comparing the objects mentioned in generated descriptions against the ground-truth annotations. It reports two complementary metrics: $\text{CHAIR}_I$ measures the fraction of hallucinated objects among all objects mentioned, while $\text{CHAIR}_S$ measures the fraction of captions that contain at least one hallucinated object. Formally,
    \begin{equation}
        \text{CHAIR}_I = \frac{|\{\text{halluc.\ objects}\}|}{|\{\text{mentioned objects}\}|}, \quad
        \text{CHAIR}_S = \frac{|\{\text{halluc.\ captions}\}|}{|\{\text{all captions}\}|}.
    \end{equation}
    Following the standard evaluation protocol established by OPERA~\citep{huang2024opera} and adopted by subsequent work~\citep{zhang2025shallow}, we evaluate on the same 500 images sampled from the MSCOCO val2014 split~\citep{lin2014microsoft}, which is annotated with 80 object categories. For each image, we use the fixed query prompt \textit{``Please describe this image in detail.''} to elicit free-form captions from the model.
    \item \textbf{POPE}~\citep{li2023evaluating} queries models with binary yes/no questions about object presence across 500 images from MSCOCO, A-OKVQA, and GQA. Negative samples are constructed under three strategies---random, popular, and adversarial---and performance is reported in terms of accuracy, precision, recall, and F1 score.
\end{itemize}

\paragraph{GPT-4 Evaluation.}
LLaVA-Bench (In-the-Wild) and MM-Vet both rely on GPT-4 as an automated judge. As \texttt{gpt-4-0613}, which is commonly used in prior work, \textbf{has been deprecated}, we instead use \texttt{gpt-4o-2024-11-20} as the evaluator, with a maximum output length of 1,024 tokens.

\section{Implementation Details}
\label{appendix:implementation}

\noindent\textbf{Models and Tokenization.} We evaluate \texttt{Image Key Steering} on four representative MLLMs spanning two parameter scales and two visual tokenization regimes. LLaVA-1.5-7B, LLaVA-1.5-13B~\citep{liu2024visual}, and VILA-13B~\citep{lin2024vila} encode each image into a fixed number of visual tokens, whereas Qwen2VL-7B~\citep{wang2024qwen2} produces a variable number of visual tokens depending on the input resolution. This selection allows us to examine whether our intervention generalizes across both fixed-length and dynamic-resolution tokenization paradigms, as well as across model capacities.

\noindent\textbf{Steering Layer Set $\mathcal{L}$.} For each model, the steering layer set $\mathcal{L}$ is selected once from the layer-wise representation analysis in \S\ref{subsec:two-asymmetries}, without using benchmark performance, and is then frozen across all benchmarks. Concretely, for LLaVA-1.5-7B (32 decoder layers in total) we use $\mathcal{L}=\{23,\ldots,31\}$; for LLaVA-1.5-13B (40 layers) we use $\mathcal{L}=\{24,\ldots,39\}$; for VILA-13B (40 layers) we use $\mathcal{L}=\{22,\ldots,39\}$; and for Qwen2VL-7B (28 layers) we use $\mathcal{L}=\{21,\ldots,27\}$.

\noindent\textbf{Amplification Factor $\alpha$.} The amplification factor $\alpha$ is selected at the category level rather than per benchmark. For each model, we use a randomly sampled 10\% subset of MME, CV-Bench\textsuperscript{2D}, and POPE to select $\alpha$ for general vision-language understanding, vision-centric reasoning, and visual hallucination, respectively, using each benchmark's primary metric. Once selected, $\alpha$ is frozen and applied unchanged to every benchmark in the corresponding category; no benchmark receives an individually tuned value. The specific values used per model are as follows. For LLaVA-1.5-7B, we use $\alpha=1.5$ for general understanding and vision-centric reasoning, and $\alpha=2.4$ for visual hallucination. For LLaVA-1.5-13B, $\alpha$ falls within a relatively small range $[1.8, 2.0]$ across all three categories. For Qwen2VL-7B, $\alpha$ also falls in a relatively small range $[1.1, 1.3]$ across all categories. For VILA-13B, we use $\alpha=4.0$ across all categories. Table~\ref{tab:alpha-heldout} evaluates the selected LLaVA-1.5-7B configurations on the remaining 90\% of the three selection benchmarks, while Table~\ref{tab:ablation-alpha} shows robustness over a broad range of $\alpha$.

\begin{table}[h!]
\centering
\vspace{-5mm}
\caption{Evaluation on the held-out 90\% of each $\alpha$-selection benchmark using LLaVA-1.5-7B. The 10\% subsets used for selection are excluded from these scores.}
\vspace{2mm}
\label{tab:alpha-heldout}
\resizebox{0.92\textwidth}{!}{
\begin{tabular}{l||lccc}
\toprule
\rowcolor{gray!20}
\textbf{Category} & \textbf{Benchmark / Metric} & \textbf{Selected $\alpha$} & \textbf{Base} & \textbf{+ Steering} \\
\midrule
General vision-language & MME $\uparrow$ & 1.5 & 1507.3 & \textbf{1522.4} \\
Vision-centric reasoning & CV-Bench\textsuperscript{2D} $\uparrow$ & 1.5 & 56.6 & \textbf{61.7} \\
Visual hallucination & POPE Acc $\uparrow$ & 2.4 & 83.5 & \textbf{86.6} \\
\bottomrule
\end{tabular}
}
\end{table}
The improvements persist when the selection examples are removed from evaluation: $+15.1$ points on MME, $+5.1$ on CV-Bench\textsuperscript{2D}, and $+3.1$ on POPE accuracy. Separately, Table~\ref{tab:ablation-kv} uses one fixed configuration, $\alpha=1.5$ and $\mathcal{L}=\{23,\ldots,31\}$, across MME, MMVP, and POPE, demonstrating that the method remains effective without benchmark-specific $\alpha$ values.

\noindent\textbf{Visual Prior Estimation.} The input-agnostic visual prior $\boldsymbol{\mu}^{(l)}_{K}$ at each steering layer $l \in \mathcal{L}$ is estimated from a small unlabeled image set sampled from the benchmark's own image distribution via a single forward pass, following Eq.~\ref{eq:prior-fixed} and Eq.~\ref{eq:prior-variable}. For Qwen2VL steering, the pooled post-mRoPE prior is additionally averaged across KV heads and broadcast over heads and image-token positions. The Qwen2VL energy analysis in Appendix~\S\ref{appendix:qwen_findings} retains the KV-head dimension. This calibration uses raw images only, never questions, answers, labels, model predictions, or evaluation metrics. Because the images come from the benchmark's own image pool, the primary protocol is unsupervised but transductive. We use $200$ images for each benchmark, with the sole exception of LLaVA\textsuperscript{W}~\citep{liu2024visual}, whose complete image set contains only $24$ images; in this case we use all $24$. Table~\ref{tab:ablation-calib} compares task-specific and COCO calibration on three benchmarks. Table~\ref{tab:ablation-calib-disjoint} extends the comparison to five additional settings across three model families, using one fixed set of $200$ COCO images disjoint from all evaluation images and keeping $\alpha$ and $\mathcal{L}$ unchanged. We retain task-specific calibration as the primary protocol and report these task-agnostic controls separately.

\noindent\textbf{Inference and Evaluation Variance.} \texttt{Image Key Steering} is applied purely at inference time: it does not modify any model weights, requires no gradient computation, and introduces no additional learnable parameters. The only modification is the rescaling of the instance-aware residual of image Keys at the selected layers, as defined in Eq.~\ref{eq:iks}. The computational overhead is negligible, as the prior $\boldsymbol{\mu}^{(l)}_{K}$ is precomputed once and steering amounts to an elementwise operation on the image Key projections. All benchmark generations use sampling-disabled decoding (\texttt{do\_sample=False}; temperature $0$ where applicable), so repeated generation under a fixed configuration is deterministic. For GPT-judged benchmarks, we repeat each evaluation three times; the standard deviation is at most $0.1$ in most settings and does not exceed $0.2$ in any setting, while the gains range from $0.9$ to $1.7$ points on LLaVA\textsuperscript{W} and from $0.4$ to $2.3$ points on MM-Vet. The maximum number of newly generated tokens is set to $512$ for CHAIR~\citep{rohrbach2018object}.

\noindent\textbf{Paired Bootstrap Confidence Intervals.}
To quantify uncertainty over evaluation examples, we supplement the Qwen2VL-7B results with $10{,}000$ paired bootstrap resamples. We sample images jointly for the base model and Image Key Steering, retaining all questions associated with each sampled image. For every resample, we recompute the official benchmark scores and their difference, preserving the paired comparisons and the grouped-question structure of MME. Table~\ref{tab:qwen-paired-bootstrap} reports the resulting $95\%$ confidence intervals for the score differences. Both intervals exclude zero, supporting positive improvements on these two benchmarks under paired resampling. These intervals quantify uncertainty over evaluation examples, distinct from generation-sampling and evaluator variability.

\begin{table}[htbp]
\centering
\caption{Paired bootstrap confidence intervals for Qwen2VL-7B using $10{,}000$ image-level resamples. Differences are computed as Image Key Steering minus Base.}
\label{tab:qwen-paired-bootstrap}
\small
\begin{tabular}{l||cccc}
\toprule
\rowcolor{gray!20}
\textbf{Benchmark} & \textbf{Base} & \textbf{+ Steering} & \textbf{Difference} & \textbf{$95\%$ CI of difference} \\
\midrule
MME $\uparrow$ & 1684.6 & \textbf{1690.9} & $+6.3$ & $[+2.8,+9.7]$ \\
CV-Bench\textsuperscript{2D} $\uparrow$ & 63.5 & \textbf{64.4} & $+0.9$ & $[+0.2,+1.6]$ \\
\bottomrule
\end{tabular}
\end{table}

\begin{figure*}[t]
  \centering
  \includegraphics[width=\textwidth]{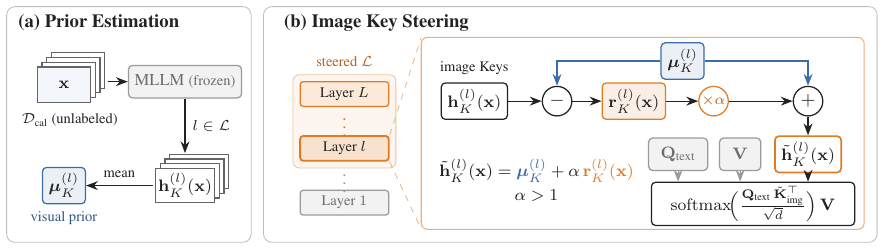}
  \caption{\textbf{Overview of \texttt{Image Key Steering}.}
  \textbf{(a)}~The visual prior $\boldsymbol{\mu}^{(l)}_{K}$ is estimated once, offline, by averaging the image Key projections $\mathbf{h}^{(l)}_{K}(\mathbf{x})$ of a frozen MLLM over a small unlabeled image set $\mathcal{D}_{\text{cal}}$ (a single forward pass per image).
  \textbf{(b)}~At inference, in each deep layer $l\in\mathcal{L}$, the instance-aware residual $\mathbf{r}^{(l)}_{K}(\mathbf{x})=\mathbf{h}^{(l)}_{K}(\mathbf{x})-\boldsymbol{\mu}^{(l)}_{K}$ is amplified by $\alpha>1$ and added back to the prior (Eq.~\ref{eq:iks}). The steered image Keys then enter text-to-image attention.
  Text Queries, all Values, all other layers and all weights are unchanged (gray), so the method is training-free.}
  \label{fig:method}
\end{figure*}

\section{Actual-Query Logit and Attention-Distribution Analysis}
\label{appendix:logit-analysis}

Representation energy alone does not determine dot-product attention: a high-energy Key component may be weakly aligned with the model's Queries, while a lower-energy component may still change the resulting distribution. We therefore repeat the prior--residual analysis after projecting the decomposed image Keys onto the model's actual post-RoPE text Queries. For an image Key, the T2I logit decomposes as
\begin{equation}
z_{\mathrm{img}}
=
\frac{\mathbf{q}^{\top}\mathbf{K}}{\sqrt{d}}
=
\frac{\mathbf{q}^{\top}\boldsymbol{\mu}_{K}}{\sqrt{d}}
+
\frac{\mathbf{q}^{\top}\mathbf{r}_{K}}{\sqrt{d}}.
\label{eq:logit-decomposition}
\end{equation}
We use 32 calibration images and 16 evaluation images with disjoint identities from MMVP. We measure the squared logit contribution of each component and the resulting attention distributions. For the distribution controls, all non-image Keys remain unchanged; lower Jensen--Shannon (JS) divergence indicates greater similarity to the original attention distribution.

\begin{table}[h!]
\centering
\caption{Actual-Query decomposition of image-Key logits and attention distributions on LLaVA-1.5-7B. The two JS entries in each cell correspond to the prior-only and residual-only controls, respectively; lower is more similar to the original attention distribution.}
\label{tab:actual-query-logits}
\resizebox{\textwidth}{!}{
\begin{tabular}{l||ccccc}
\toprule
\rowcolor{gray!20}
\textbf{Layers} & \textbf{Prior logit share} & \textbf{Prior/residual RMS} & \textbf{Cross term} & \textbf{Full-context JS} & \textbf{Image-conditional JS} \\
\midrule
All    & 97.3\% & $5.95\times$ & $-1.2\%$ & 0.020 / 0.521 & 0.280 / 0.092 \\
23--31 & 97.5\% & $6.22\times$ & $-1.7\%$ & 0.016 / 0.550 & 0.259 / 0.071 \\
\bottomrule
\end{tabular}
}
\end{table}

Across all layers, the prior accounts for $97.3\%$ of the squared component logits and has $5.95\times$ the residual RMS. In layers 23--31, these values increase to $97.5\%$ and $6.22\times$, respectively, while the signed cross term remains small at $-1.7\%$. Thus, the prior's representation-level dominance persists after projection onto the model's actual Queries rather than disappearing through weak Query alignment.

The distributional controls reveal complementary roles for the two components. The full-context attention distribution is substantially closer to the prior-only distribution than to the residual-only distribution, particularly in layers 23--31 (JS: $0.016$ versus $0.550$). Under the image-conditional comparison, this relationship reverses: the original allocation among image tokens is closer to the residual-only distribution than to the prior-only distribution (JS: $0.071$ versus $0.259$). These results support a more precise interpretation: the prior supplies the dominant full-context routing scaffold, while the smaller residual more closely captures instance-aware refinement among image tokens. This logit-level evidence complements the controlled interventions in \S\ref{sec:ablation}.

\section{T2I Decomposition across Architectures}
\label{appendix:qwen_findings}

\subsection{Qwen2VL-7B under Dynamic Resolution}

\begin{figure}[ht]
    \centering
    \includegraphics[width=1\textwidth]{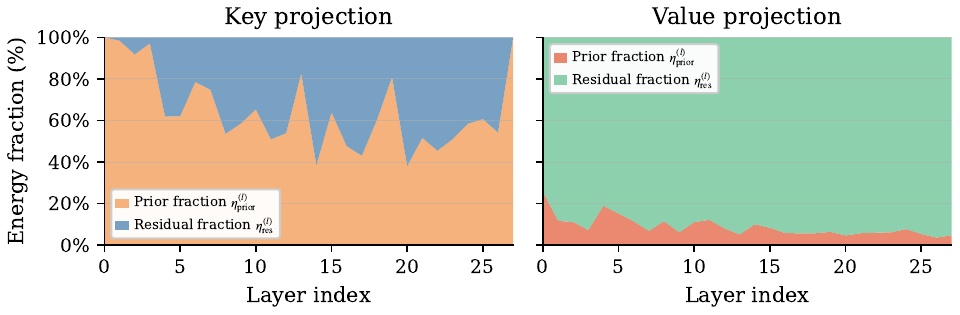}
    \caption{\textbf{Energy fractions of image Key and Value projections across decoder layers on Qwen2VL-7B.} Image Keys (\textit{Left}) have substantially larger prior fractions than Values, with $\eta_{\text{prior},K}^{(l)}$ exceeding $95\%$ at layers $0$, $1$, and $27$ and reaching around $80\%$ at intermediate peaks ($13$, $19$). Image Values (\textit{Right}) are overwhelmingly residual-dominated, with $\eta_{\text{res},V}^{(l)}$ above $74\%$ at every layer and reaching $93$--$96\%$ in deeper layers.}
    \vspace{-3mm}
    \label{fig:qwen_fraction}
\end{figure}

\begin{figure}[ht]
    \centering
    \includegraphics[width=1\textwidth]{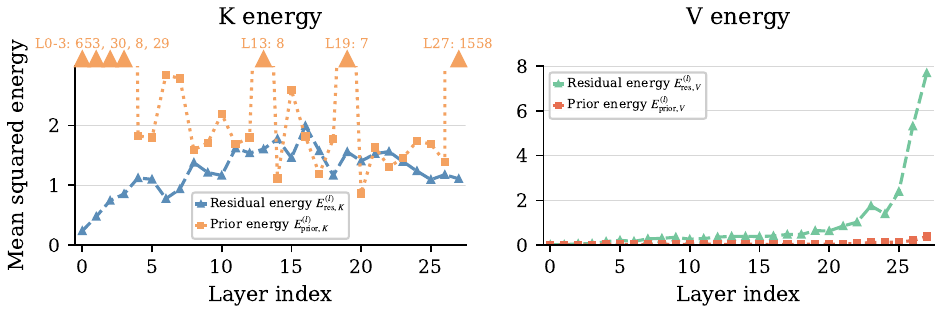}
    \caption{\textbf{Absolute energies of image Key and Value projections across decoder layers on Qwen2VL-7B.} (\textit{Left}) The Key prior energy $E_{\text{prior},K}^{(l)}$ exhibits extreme spikes at the first few layers (L0--3: $653, 30, 8, 29$), at two intermediate layers (L13: $7.67$, L19: $6.61$), and at the final layer (L27: $1558$), while the residual energy $E_{\text{res},K}^{(l)}$ stays bounded (peaking near $2.0$ at layer $16$). (\textit{Right}) The Value residual energy $E_{\text{res},V}^{(l)}$ grows nearly monotonically with depth, accelerating after layer $20$ and reaching $7.70$ at the final layer, while the Value prior energy stays below $0.4$ throughout.}
    \vspace{-3mm}
    \label{fig:qwen_energy}
\end{figure}

To verify that the two Key--Value asymmetries identified in \S\ref{subsec:two-asymmetries} are not artifacts of LLaVA-1.5-7B's fixed-length visual tokenization, we replicate our decomposition on Qwen2VL-7B~\citep{wang2024qwen2}, which uses a dynamic-resolution visual encoder that produces a variable number of image tokens per input. We use the global-average-pooled prior in Eq.~\ref{eq:prior-variable} for the Qwen2VL energy analysis, retaining the KV-head dimension, with a calibration set $\mathcal{D}_{\text{cal}}$ sampled from MME~\citep{fumme25}. Figs.~\ref{fig:qwen_fraction} and \ref{fig:qwen_energy} report the energy fractions and absolute energies across the $28$ decoder layers of Qwen2VL-7B.

The prior is estimated by averaging tokens within each image and then averaging images equally. For image $i$ with $N_i$ visual tokens, let $\mathbf{h}_i\in\mathbb{R}^{N_i\times d}$, where $d$ includes the KV-head and channel dimensions. Omitting layer indices, the component energies and reported fractions are
\[
\begin{aligned}
E_{\mathrm{prior}}
&=\frac{\|\boldsymbol{\mu}\|_2^2}{d},
&
E_{\mathrm{res}}
&=\frac{1}{|\mathcal{D}_{\text{cal}}|}\sum_{i=1}^{|\mathcal{D}_{\text{cal}}|}
\frac{\|\mathbf{h}_i-\mathbf{1}_{N_i}\boldsymbol{\mu}^{\top}\|_F^2}{N_i d},
\\
\eta_{\mathrm{prior}}
&=\frac{E_{\mathrm{prior}}}{E_{\mathrm{prior}}+E_{\mathrm{res}}},
&
\eta_{\mathrm{res}}
&=1-\eta_{\mathrm{prior}},
\end{aligned}
\]
Broadcasting the prior over $N_i$ tokens and applying the same normalization gives $\|\boldsymbol{\mu}\|_2^2/d$. Thus, images with more tokens do not receive greater weight, and the fractions are computed after averaging the component energies.

\paragraph{Asymmetry 1: Keys have larger prior fractions than Values.}
Qwen2VL-7B also exhibits a pronounced contrast between Key and Value composition. As shown in Fig.~\ref{fig:qwen_fraction} (\textit{Right}), the residual fraction of image Values exceeds $74\%$ at every layer and climbs above $93\%$ for $l \geq 13$, reaching $96.4\%$ at layer $26$. On the Key side (see Fig.~\ref{fig:qwen_fraction}, \textit{Left}), the prior fraction $\eta_{\text{prior},K}^{(l)}$ exceeds $95\%$ at layers $0$, $1$, and $27$, reaches around $80\%$ at layers $13$ and $19$, and lies around $40$--$60\%$ across many intermediate layers. Qwen2VL uses a prior pooled across token positions, while LLaVA uses a separate prior at each token position. Across layers, Keys consistently contain a larger prior fraction than Values, while Values remain strongly residual-dominated.

\noindent\textbf{Positional structure in the pooled residual.}
Under the pooled prior (Eq.~\ref{eq:prior-variable}), positional structure shared across images remains in the residual. To quantify it, we resize all images to $448\times448$, yielding an identical grid of $N=256$ image tokens, and decompose each token as $\mathbf{h}_n(\mathbf{x}) = \bar{\boldsymbol{\mu}} + (\boldsymbol{\mu}_n - \bar{\boldsymbol{\mu}}) + (\mathbf{h}_n(\mathbf{x}) - \boldsymbol{\mu}_n)$, where $\boldsymbol{\mu}_n$ is the per-position mean over images and $\bar{\boldsymbol{\mu}}=\frac{1}{N}\sum_n \boldsymbol{\mu}_n$. The three terms capture global, positional, and instance components, and the pooled residual energy equals the sum of the positional and instance energies. Over $300$ MME images, in the steered layers ($21$--$27$), the positional term accounts for only $14.3\%$ of the pooled Key residual energy and $6.8\%$ of the pooled Value residual energy. Both asymmetries persist with the position-wise decomposition. Averaged over steering layers $21$--$27$, the shared (global + positional) component accounts for $65.6\%$ of Key energy and $12.0\%$ of Value energy. The image-dependent Key energy peaks at layer $14$ and declines by $41\%$ by layer $27$, while the corresponding Value energy grows by more than two orders of magnitude across the decoder. Steering with a position-wise prior in the same fixed-resolution setting yields an MME-P gain comparable to the pooled prior ($1659.6 \to 1670.3$ vs.\ $1669.0$). Both steering controls operate after mRoPE and apply the same KV-head averaging rule, differing only in whether the prior is pooled over token positions or estimated position-wise.

\paragraph{Asymmetry 2 holds: instance-aware content accumulates in Values but not in deep-layer Keys.}
The across-layer evolution is even more pronounced on Qwen2VL-7B. As shown in Fig.~\ref{fig:qwen_energy} (\textit{Right}), $E_{\text{res},V}^{(l)}$ grows nearly monotonically from $0.019$ at layer $0$ to $7.70$ at layer $27$, with a $\sim$$9\times$ jump in the last $7$ layers alone. The Key residual $E_{\text{res},K}^{(l)}$ follows a very different trajectory (see Fig.~\ref{fig:qwen_energy}, \textit{Left}): it rises to a modest peak of $1.99$ at layer $16$ and then drifts downward, settling near $1.1$ at layer $27$. As on LLaVA, the instance-aware residual of Keys plateaus and decays in precisely the layers where Values are at their richest.

\paragraph{Boundary and intermediate Key-prior spikes.}
A feature of Qwen2VL-7B that is more pronounced than in LLaVA is the presence of extreme Key-prior energy spikes at specific layers: $E_{\text{prior},K}^{(l=0)} = 653$ and $E_{\text{prior},K}^{(l=27)} = 1558$ are two to three orders of magnitude above mid-network values of $1$--$3$, and two intermediate layers (L13: $7.67$, L19: $6.61$) show smaller but distinct spikes. At the boundary layers $0$, $1$, and $27$, the residual accounts for less than $5\%$ of the summed prior and residual Key energies (\eg, $0.0\%$ at L0 and $0.1\%$ at L27). At L13 and L19, the prior fraction is around $80\%$, with a correspondingly larger residual share. The absolute residual energy remains bounded across these layers (Fig.~\ref{fig:qwen_energy}), so the largest Key-energy spikes are concentrated in the shared prior.

\paragraph{Summary.}
Qwen2VL-7B exhibits the same broad contrast between Keys and Values: Keys have substantially larger prior fractions than Values, and their residual energy declines after its mid-layer peak, while Values are overwhelmingly residual-dominated and accumulate instance-aware energy nearly monotonically with depth. These findings extend the composition and depth-wise contrasts observed on LLaVA-1.5-7B to a model with dynamic-resolution visual tokenization.

\subsection{InternVL3-8B}
\label{appendix:internvl3}

We extend the layer-wise decomposition to InternVL3-8B. We estimate token-pooled priors (Eq.~\ref{eq:prior-variable}) for image Keys after RoPE and for image Values, retaining the KV-head dimension. We use the same $300$ MME images as in the fixed-resolution Qwen2VL analysis, resizing each image to $448\times448$ and processing it as a single tile with $256$ visual tokens. Keys have larger prior fractions than Values at all $28$ decoder layers. Averaged across layers, the prior accounts for $65.3\%$ of Key energy, while the residual accounts for $86.0\%$ of Value energy. Table~\ref{tab:internvl3-decomposition} summarizes four equal-depth intervals; entries are layer averages, and residual energies are reported per image token.

\begin{table}[htbp]
\centering
\caption{Key--Value decomposition on InternVL3-8B over four seven-layer intervals. Entries are layer averages; residual energies are reported per image token.}
\label{tab:internvl3-decomposition}
\resizebox{\textwidth}{!}{
\begin{tabular}{l||rrrr}
\toprule
\rowcolor{gray!20}
\textbf{Layers} & \textbf{Key prior (\%)} & \textbf{Value residual (\%)} & \textbf{Key residual energy} & \textbf{Value residual energy} \\
\midrule
0--6   & 80.5 & 75.7 & 628.2 & 37.6 \\
7--13  & 59.9 & 86.5 & 656.6 & 181.5 \\
14--20 & 58.1 & 89.0 & 605.1 & 238.9 \\
21--27 & 62.6 & 92.6 & 538.6 & 1741.6 \\
\bottomrule
\end{tabular}
}
\end{table}

From layers $7$--$13$ to $21$--$27$, mean Key residual energy decreases by $18.0\%$, whereas mean Value residual energy grows $9.6$-fold. These interval-level trends coexist with layer-wise fluctuations. They extend the overall Key--Value composition contrast and opposing middle-to-late residual trends to another model family, without implying identical layer profiles across architectures.

\section{Origin of the Key--Value Asymmetry}
\label{appendix:origin-asymmetry}
\begin{figure}[ht]
    \centering
    \includegraphics[width=1\textwidth]{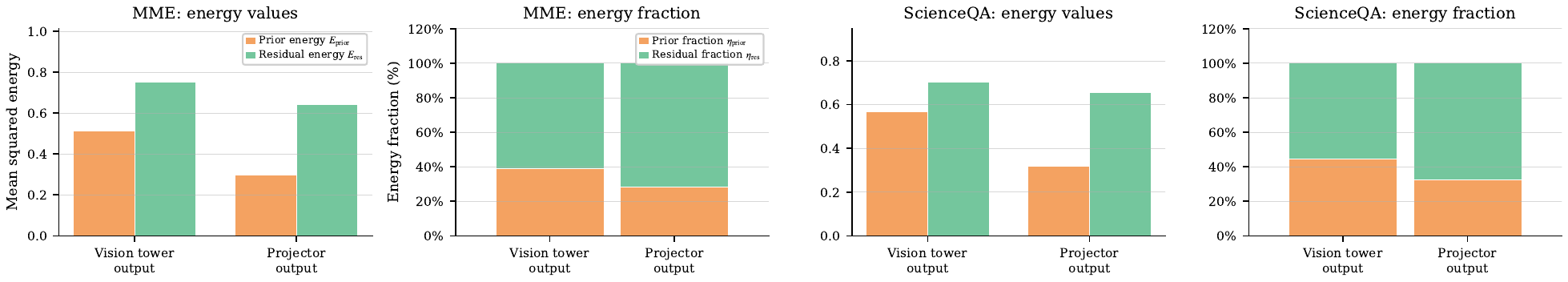}
    \caption{\textbf{Decomposition of upstream visual representations on LLaVA-1.5-7B.} We apply the prior/residual decomposition (Eq.~\ref{eq:decomp}) to image token representations at the vision tower output (second last ViT layer) and the projector output, on MME (\textit{Left two}) and ScienceQA (\textit{Right two}). At both stages and on both benchmarks, the instance-aware residual dominates the total energy ($55$--$72\%$), with the projector further increasing the residual fraction. This contrasts sharply with the decoder's Key projections, where the prior accounts for over $78\%$ of the energy across all layers (see Fig.~\ref{fig:finding1}), indicating that the Key--Value asymmetry originates in the decoder rather than the visual frontend.}
    \vspace{-3mm}
    \label{fig:vision_pipeline}
\end{figure}

The Key--Value asymmetry documented in \S\ref{subsec:two-asymmetries} shows that image Keys are prior-dominated while image Values are residual-dominated throughout the decoder. We investigate whether this asymmetry is already present in the upstream visual representations or is introduced by the decoder itself. We apply the same energy decomposition of Eq.~\ref{eq:decomp} to image token representations at two pre-decoder modules in LLaVA-1.5-7B, namely the second last layer output of the vision tower and the output of the multimodal projector. As shown in Fig.~\ref{fig:vision_pipeline}, on both MME and ScienceQA, the instance-aware residual already accounts for the majority of the total energy at the vision tower output ($61.0\%$ and $55.6\%$, respectively), and this fraction further increases after the projector ($71.6\%$ and $67.5\%$). The representations entering the decoder are thus predominantly instance-aware, and the projector amplifies rather than suppresses this property. Once these same representations pass through the decoder's Key projection $\mathbf{W}^{(l)}_K$, however, the picture reverses: the prior-energy fraction of image Keys jumps to roughly $88\%$ at layer~$0$ and remains above $78\%$ across all $32$ layers. The Value projections, by contrast, preserve the residual-dominated composition of their input throughout (see Fig.~\ref{fig:finding1}). Since both projections receive the same input, the asymmetry is introduced specifically by $\mathbf{W}^{(l)}_K$.

Although a full explanation of this asymmetry remains an open question, our findings consistently point to the decoder's Key projection as the source of the routing--content gap, rather than the visual frontend. Image Key Steering is designed to intervene at precisely this point (\S\ref{sec:method}).

\section{Connection to Visual Token Pruning}
\label{appendix:pruning-discussion}
Our two asymmetries offer a possible explanation for recent visual token pruning methods~\citep{chen2024image, lin2025boosting, fan2026visual, han2025adav}, which downsample image tokens in early layers and withdraw them in deep layers with little performance loss. In early-to-middle layers, image Keys are prior-dominated and only a small residual distinguishes tokens. In deep layers this residual further diminishes, so the routing channel carries little instance-aware information to lose even though Values remain rich. Pruning exploits this redundancy to reduce compute, whereas \texttt{Image Key Steering} (\S\ref{sec:method}) takes the opposite route and strengthens the instance-aware component of Keys directly.

\section{Additional Ablation Experiments}
\label{appendix:ablation}
This section complements the analyses of \texttt{Image Key Steering} in \S\ref{sec:ablation} with studies of amplification strength, calibration distribution, transfer under a fully fixed configuration, and image-specific residual correspondence under matched perturbation norms.

\begin{wraptable}{r}{0.58\textwidth}
\vspace{-6mm}
\centering
\caption{Sensitivity to $\alpha$ on LLaVA-1.5-13B with $\mathcal{L}=\{24,\ldots,39\}$. $\alpha=1.0$ corresponds to the original model. MM-Vet results are reported as mean$\pm$std over 3 runs to account for the variance of GPT-based evaluation.}
\label{tab:ablation-alpha}
\resizebox{0.58\textwidth}{!}{
\begin{tabular}{l||cccccc}
\toprule
\rowcolor{gray!20}
\textbf{Metric} & $\alpha=1.0$ & $\alpha=1.2$ & $\alpha=1.4$ & $\alpha=1.6$ & $\alpha=1.8$ & $\alpha=2.0$ \\
\midrule
MME      & 1529.9 & 1532.6 & 1541.9 & 1545.9 & \textbf{1556.6} & 1536.0 \\
POPE Acc & 85.47  & 87.15  & 87.32  & 87.41  & \textbf{87.48}  & 87.01  \\
MM-Vet   & 34.9$_{\pm\text{0.1}}$ & 34.9$_{\pm\text{0.1}}$ & 35.1$_{\pm\text{0.2}}$ & 35.6$_{\pm\text{0.1}}$ & \textbf{35.8}$_{\pm\text{0.1}}$ & 35.4$_{\pm\text{0.2}}$ \\
\bottomrule
\end{tabular}
}
\vspace{-3mm}
\end{wraptable}
\noindent\textbf{Sensitivity to $\alpha$.}
The amplification factor $\alpha$ in Eq.~\ref{eq:iks} controls how strongly the instance-aware Key residual is boosted. Table~\ref{tab:ablation-alpha} examines its effect on LLaVA-1.5-13B with $\mathcal{L}=\{24,\ldots,39\}$. All three benchmarks exhibit a consistent trend: performance improves as $\alpha$ increases from $1.0$ to $1.8$ (\eg, MME: $1529.9 \to 1556.6$, MM-Vet: $34.9 \to 35.8$), peaks at $\alpha=1.8$, and drops slightly at $\alpha=2.0$ while still remaining above the baseline. For MM-Vet, we report mean and standard deviation over 3 independent runs to account for the inherent variance of the GPT-4 judge. The gain from $\alpha=1.0$ to the optimal $\alpha=1.8$ is substantially larger than the observed run-to-run variation (\ie, $+0.9$ $vs.$ $\leq 0.2$). Overall, \texttt{Image Key Steering} is robust across a wide range of amplification strengths.

\begin{table}[htbp]
\centering
\caption{Robustness to calibration distribution. Both sets contain $200$ images; the task-agnostic set is randomly sampled from COCO val~\citep{lin2014microsoft}. All results use LLaVA-1.5-7B with $\alpha=1.5$ and $\mathcal{L}=\{23,\ldots,31\}$.}
\label{tab:ablation-calib}
\resizebox{0.62\textwidth}{!}{
\begin{tabular}{l||ccc}
\toprule
\rowcolor{gray!20}
\textbf{Calibration Set} & \textbf{MME} & \textbf{SEED\textsuperscript{I}} & \textbf{CV-Bench\textsuperscript{2D}} \\
\midrule
Task-specific           & 1520.6 & 61.1 & 61.4 \\
COCO val   & 1518.9 & 60.8 & 61.2 \\
\bottomrule
\end{tabular}
}
\end{table}
\noindent\textbf{Robustness to calibration distribution.}
Since the Key prior is input-agnostic (Fig.~\ref{fig:cross_input}), we expect its estimate to be relatively insensitive to moderate calibration-distribution shifts. Replacing the task-specific images with $200$ COCO val~\citep{lin2014microsoft} images changes performance only slightly on these three benchmarks (\eg, MME: $1520.6$ $vs.$ $1518.9$, CV-Bench\textsuperscript{2D}: $61.4$ $vs.$ $61.2$), suggesting that the prior estimate transfers across these image sources.

\begin{table}[htbp]
\centering
\caption{Extended calibration control. The task-specific and disjoint COCO columns report Image Key Steering with the same $\alpha$ and $\mathcal{L}$. A single fixed set of $200$ COCO images, disjoint from all evaluation images, is used across all five settings.}
\label{tab:ablation-calib-disjoint}
\resizebox{\textwidth}{!}{
\begin{tabular}{ll||ccc}
\toprule
\rowcolor{gray!20}
\textbf{Model} & \textbf{Benchmark / Metric} & \textbf{Base} & \textbf{Task-specific} & \textbf{Disjoint COCO} \\
\midrule
LLaVA-1.5-7B & LLaVA\textsuperscript{W} $\uparrow$ & 59.2 & 60.9 & 60.7 \\
LLaVA-1.5-7B & MMVP $\uparrow$ & 3.33 & 12.0 & 11.3 \\
LLaVA-1.5-7B & CHAIR$_I$ $\downarrow$ & 15.2 & 9.8 & 9.8 \\
Qwen2VL-7B & MME $\uparrow$ & 1684.6 & 1690.9 & 1693.5 \\
VILA-13B & MME $\uparrow$ & 1552.6 & 1578.6 & 1577.6 \\
\bottomrule
\end{tabular}
}
\end{table}
We extend this check to LLaVA\textsuperscript{W}, MMVP, and CHAIR on LLaVA-1.5-7B, and to MME on Qwen2VL-7B and VILA-13B (Table~\ref{tab:ablation-calib-disjoint}). The same fixed set of $200$ COCO images is used across all five settings and is disjoint from all evaluation images; $\alpha$ and $\mathcal{L}$ remain unchanged to isolate the calibration choice. Gains over the base model persist in every added setting: MMVP retains an improvement from $3.33$ to $11.3$, CHAIR$_I$ remains at $9.8$, and both additional model families improve on MME. Together, Tables~\ref{tab:ablation-calib} and~\ref{tab:ablation-calib-disjoint} cover eight settings across three model families, supporting the transfer of prior estimates across the tested calibration sources.

\noindent\textbf{Transfer with a fully fixed configuration.}
We additionally evaluate LLaVA-OneVision-7B~\citep{li2024llavaonevision} with one fixed set of $200$ unlabeled COCO images, disjoint from all evaluation images, and the same $\alpha=1.5$ and $\mathcal{L}=\{20,\ldots,27\}$ across MME, MMVP, and POPE. These benchmarks cover general vision-language understanding, vision-centric reasoning, and visual hallucination, respectively. The calibration set and steering configuration are fixed before evaluation, without using performance on these benchmarks for selection. Table~\ref{tab:fixed-config-transfer} shows positive gains across all three categories: $+15.3$ points on MME, $+2.0$ percentage points on MMVP, and $+0.7$ percentage points in POPE accuracy. This control supports cross-category transfer with calibration, amplification strength, and steering layers jointly fixed.

\begin{table}[htbp]
\centering
\caption{Cross-category transfer on LLaVA-OneVision-7B with one fixed calibration set, amplification factor, and steering layer set.}
\label{tab:fixed-config-transfer}
\small
\begin{tabular}{l||cccc}
\toprule
\rowcolor{gray!20}
\textbf{Method} & \textbf{MME $\uparrow$} & \textbf{MMVP $\uparrow$} & \textbf{POPE Acc $\uparrow$} & \textbf{POPE F1 $\uparrow$} \\
\midrule
Base & 1580.0 & 32.0 & 84.0 & 83.5 \\
\texttt{Image Key Steering} & \textbf{1595.3} & \textbf{34.0} & \textbf{84.7} & \textbf{83.8} \\
\bottomrule
\end{tabular}
\end{table}

\subsection{Norm-Matched Cross-Image Residual Control}
\label{appendix:norm-control}
To test whether steering benefits from the residual's correspondence with the current image, we replace the added residual with one from a different image while matching the perturbation norm. For an image $\mathbf{x}_i$, we take a donor residual from $\mathbf{x}_j$, $j\neq i$, at the same layer and image-token positions, and rescale it to match the Frobenius norm of the current image's residual:
\begin{align}
\widetilde{\mathbf{h}}^{(l)}_K(\mathbf{x}_i)
&= \mathbf{h}^{(l)}_K(\mathbf{x}_i) + (\alpha-1)\widehat{\mathbf{r}}^{(l)}_K(\mathbf{x}_j),
\qquad j\neq i, \\
\bigl\|\widehat{\mathbf{r}}^{(l)}_K(\mathbf{x}_j)\bigr\|_F
&= \bigl\|\mathbf{r}^{(l)}_K(\mathbf{x}_i)\bigr\|_F.
\nonumber
\end{align}
We use LLaVA-1.5-7B with $\alpha=1.5$ and $\mathcal{L}=\{23,\ldots,31\}$, keeping the calibrated prior and all other settings identical between the instance-matched and cross-image conditions. This matches the norm of the added perturbation; the resulting Key norms and attention distributions may still differ. We also include generic image-Key scaling, $\widetilde{\mathbf{h}}^{(l)}_K=1.5\mathbf{h}^{(l)}_K$, in the same layers.

\begin{table}[htbp]
\centering
\caption{Residual correspondence at matched perturbation norm on LLaVA-1.5-7B. The cross-image control replaces the added instance-matched residual with an equally large perturbation derived from another image.}
\label{tab:norm-matched-residual}
\begin{tabular}{l||cc}
\toprule
\rowcolor{gray!20}
\textbf{Intervention} & \textbf{MME $\uparrow$} & \textbf{CV-Bench\textsuperscript{2D} $\uparrow$} \\
\midrule
Base & 1504.8 & 56.8 \\
Generic image-Key scaling & \textbf{1524.4} & 58.3 \\
Norm-matched cross-image residual & 1504.9 & 56.8 \\
Instance-matched residual steering & 1520.6 & \textbf{61.4} \\
\bottomrule
\end{tabular}
\end{table}
As shown in Table~\ref{tab:norm-matched-residual}, the cross-image residual leaves both scores essentially at baseline, whereas instance-matched steering improves MME by $15.8$ points and CV-Bench\textsuperscript{2D} by $4.6$ points. Generic scaling achieves a higher MME score but a smaller CV-Bench\textsuperscript{2D} gain. These results support a role for image-specific residual correspondence beyond the magnitude of the added perturbation alone.

\section{Qualitative Analysis}
\label{appendix:qualitative}
\begin{figure}[ht]
    \centering
    \includegraphics[width=1\textwidth]{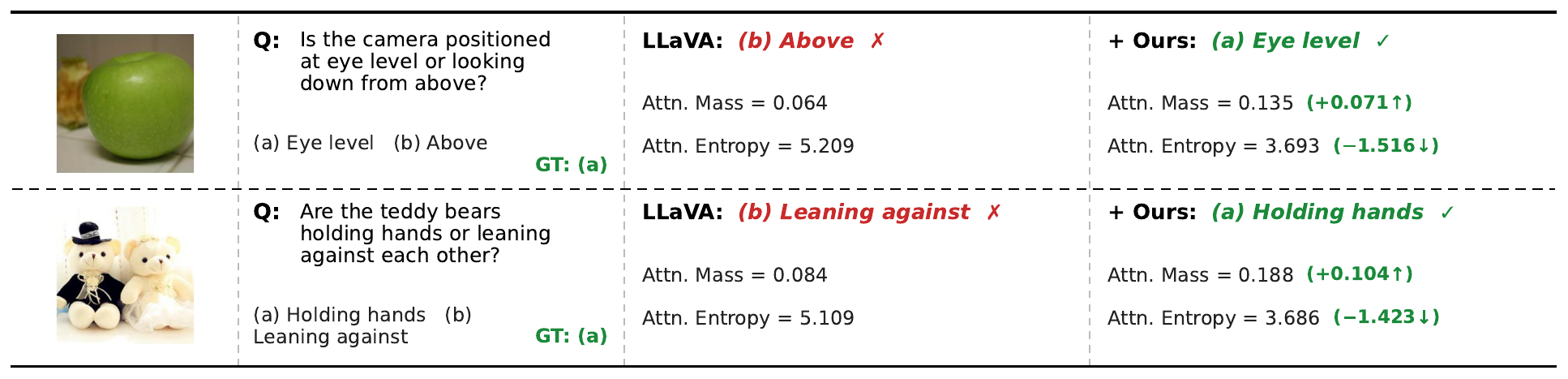}
    \vspace{-5mm}
    \caption{\textbf{Qualitative examples from MMVP on LLaVA-1.5-7B.} Each example shows the baseline prediction (LLaVA) and the prediction with \texttt{Image Key Steering} (+ Ours), with \textcolor{green!60!black}{\ding{51}}/\textcolor{red}{\ding{55}} indicating correctness against the ground truth (GT). We report two attention statistics averaged across all heads in the steering layers $\mathcal{L}$: Attn.\ Mass (total attention weight allocated to image tokens) and Attn.\ Entropy (per-head Shannon entropy of the T2I attention distribution over image tokens, averaged across heads). Image Key Steering increases attention mass and reduces entropy, enabling the model to attend more selectively to visual evidence and correct its prediction.}
    \vspace{-3mm}
    \label{fig:qualitative}
\end{figure}
Fig.~\ref{fig:qualitative} shows how Image Key Steering corrects visual grounding failures on MMVP that the LLaVA-1.5-7B baseline gets wrong. Both examples require fine-grained visual discrimination: judging camera angle and recognizing a subtle spatial relationship between objects. The baseline model answers both incorrectly, with low attention mass on image tokens (0.064 and 0.084) and high entropy (5.209 and 5.109), indicating attention that is both weakly allocated to the image and diffusely spread across image tokens, rather than concentrated on relevant visual evidence. After applying Image Key Steering, the attention mass more than doubles (+0.071 and +0.104) while the entropy drops substantially ($-$1.516 and $-$1.423), and the model produces the correct answer in both cases. These shifts are consistent with the mechanism identified in \S\ref{sec:what-drives-t2i}: amplifying the instance-aware residual of image Keys strengthens the visual grounding of text queries, shifting attention from a diffuse, prior-driven pattern toward a more concentrated distribution over image tokens.

\section{Ethics Concerns}
\label{appendix:ethics}
As our approach operates entirely at inference time without introducing new data or parameters, it primarily inherits the ethical profile of the foundational MLLMs. However, enhancing the fine-grained visual grounding of these models inherently amplifies their dual-use potential. While improved cross-modal alignment benefits legitimate applications, it could simultaneously facilitate malicious downstream tasks, such as invasive surveillance or unauthorized visual data mining. Furthermore, increased overall accuracy may inadvertently exacerbate automation bias, leading users to over-rely on model outputs and reducing vigilance against residual hallucinations. Mitigating these risks requires adherence to responsible deployment practices and context-specific safety evaluations.

\section{Asset Licenses and Usage Terms}
\label{Appendix:License}

We use only publicly released models and benchmarks, subject to their respective licenses and usage terms. LLaVA-1.5~\citep{liu2024visual}, Qwen2-VL~\citep{wang2024qwen2} 7B, MMBench~\citep{liu2024mmbench}, LLaVA-Bench~\citep{liu2024visual}, and CV-Bench~\citep{tong2024cambrian} are released under \href{https://www.apache.org/licenses/LICENSE-2.0}{Apache-2.0}. VILA~\citep{lin2024vila} code is released under \href{https://www.apache.org/licenses/LICENSE-2.0}{Apache-2.0}, while its pretrained weights are released under \href{https://creativecommons.org/licenses/by-nc-sa/4.0/}{CC BY-NC-SA 4.0}. The underlying LLaMA/Vicuna-based weights used by LLaVA-1.5 and VILA are additionally governed by the applicable Meta LLaMA/Llama community license terms. MM-Vet~\citep{yu2023mm} code is released under \href{https://www.apache.org/licenses/LICENSE-2.0}{Apache-2.0}, while its dataset is released under \href{https://creativecommons.org/licenses/by-nc/4.0/}{CC BY-NC 4.0}. MMVP~\citep{tong2024eyes} and POPE~\citep{li2023evaluating} are released under \href{https://opensource.org/license/mit/}{MIT}. ScienceQA~\citep{lu2022learn} is released under \href{https://creativecommons.org/licenses/by-nc-sa/4.0/}{CC BY-NC-SA 4.0}. SEED-Bench~\citep{li2023seed} is released under \href{https://creativecommons.org/licenses/by-nc/4.0/}{CC BY-NC 4.0}. MSCOCO~\citep{lin2014microsoft} annotations are released under \href{https://creativecommons.org/licenses/by/4.0/}{CC BY 4.0}; use of the associated images is subject to the terms of the original image sources, including the Flickr Terms of Use where applicable. MME~\citep{fumme25} is publicly released for academic research and evaluation use.

All datasets and models used in this work are publicly available under the above licenses or usage terms. The contents of these datasets and model outputs are provided by their original creators and do not represent the views or opinions of the authors.

\section{Reproducibility}
\label{appendix:reproducibility}
\texttt{Image Key Steering} is implemented in Pytorch~\citep{paszke2019pytorch}. Experiments are conducted on NVIDIA RTX 6000 Ada 48GB GPUs. To guarantee reproducibility, our full implementation will be released at \url{https://github.com/comeandcode/image-key-steering}. Implementation details are included in Appendix~\S\ref{appendix:implementation}.

\section{Social Impact and Limitations}
\label{appendix:social}
\textbf{Positive impact.}
This work contributes to a mechanistic understanding of text-to-image attention, a critical prerequisite for building interpretable and reliable multimodal systems. As a training-free method, it can be seamlessly integrated into existing models, offering a practical solution for environments where retraining is computationally prohibitive. The resulting improvements in visual grounding are highly beneficial for applications demanding strict factual accuracy, including assistive technologies, medical diagnostics, and document analysis. Broadly, characterizing these internal attention mechanisms facilitates the diagnosis of failure modes in deployed systems, advancing ongoing research in model transparency.

\textbf{Potential negative impact.}
Consistent with general advancements in MLLM capabilities, our method carries potential dual-use risks, including the generation of highly grounded misinformation or the facilitation of automated surveillance. However, as discussed in \S\ref{appendix:ethics}, this work does not introduce new training data or model weights. Instead, it applies an inference-time intervention to existing, open-source models. Because the intervention solely manipulates existing internal representations, we do not anticipate that it meaningfully shifts the overall risk profile of these systems beyond that of their foundational base models.

A promising direction is to make the intervention learnable, for example by fine-tuning $\alpha$ or learning per-layer residual transformations on top of the frozen backbone~\citep{hu2021lora,dettmers2023qlora,wu2024reft,wang2024m2pt,mixlora,liu2025re,khattak2023maple}. We do not pursue this in the present work for two reasons. First, our goal is to provide a clean causal validation of the analysis in \S\ref{sec:what-drives-t2i}. A training-free intervention isolates the effect of relieving the Key-side routing--content gap from additional effects that additional training would introduce, ensuring that any observed gain can be attributed to the mechanism we identify rather than to incidental optimization effects. Second, formulating a suitable training objective is non-trivial. The desired property is to strengthen the instance-aware residual of image Keys while preserving the input-agnostic prior that governs routing structure. This property is not directly expressible as a standard supervised loss. Naive fine-tuning also risks collapsing the Key--Value asymmetry that makes the intervention meaningful. We consider the design of learnable variants as a direction for our future work.

\end{document}